\documentclass{article}

\usepackage[main, final]{neurips_2026}  

\usepackage[utf8]{inputenc} 
\usepackage[T1]{fontenc}    
\usepackage{hyperref}       
\usepackage{url}            
\usepackage{booktabs}       
\usepackage{amsfonts}       
\usepackage{nicefrac}       
\usepackage{microtype}      
\usepackage[table]{xcolor}        
\usepackage{amsmath}
\usepackage{array}
\usepackage{graphicx}
\usepackage{wrapfig}
\usepackage{caption}

\usepackage{xcolor}                 
\usepackage{tcolorbox}              
\tcbuselibrary{breakable}
\usepackage{listings}               
\tcbuselibrary{listings, skins}     

\definecolor{jsonkey}{RGB}{40, 86, 153}     
\definecolor{jsonstring}{RGB}{215, 95, 7}   
\definecolor{jsonnumber}{RGB}{28, 138, 55}  

\lstdefinelanguage{json}{
    basicstyle=\ttfamily\small,              
    commentstyle=\itshape\color{gray!70},
    morestring=[b]",
    morestring=[d]',
    stringstyle=\color{jsonstring},
    morekeywords={},                          
    literate=
        *{0}{{{\color{jsonnumber}0}}}1
         {1}{{{\color{jsonnumber}1}}}1
         {2}{{{\color{jsonnumber}2}}}1
         {3}{{{\color{jsonnumber}3}}}1
         {4}{{{\color{jsonnumber}4}}}1
         {5}{{{\color{jsonnumber}5}}}1
         {6}{{{\color{jsonnumber}6}}}1
         {7}{{{\color{jsonnumber}7}}}1
         {8}{{{\color{jsonnumber}8}}}1
         {9}{{{\color{jsonnumber}9}}}1
         {:}{{{\color{black!60!white}:}}}1
         {,}{{{\color{black!60!white},}}}1
         {\{}{{{\color{black!60!white}\{}}}1
         {\}}{{{\color{black!60!white}\}}}}1
         {[}{{{\color{black!60!white}[}}}1
         {]}{{{\color{black!60!white}]}}}1,
    keywordstyle=\bfseries\color{jsonkey},
    showstringspaces=false,
    breaklines=true,                         
    breakatwhitespace=true,
    tabsize=2,
}

\title{AURA: An Autonomous Retouching Agent with Photographic Visual Thinking}

\author{%
  Shuaizheng Liu$^{1,2*}$ \hspace{0.4em}
  Fangzhou Han$^{2*}$ \hspace{0.4em}
  Jiarong Liao$^{2*}$ \hspace{0.4em}
  Yujing Sun$^{1,2}$ \hspace{0.4em}
  Lingchen Sun$^{1,2}$ \\
  \bfseries Ruibin Li$^{1}$ \hspace{0.4em}
  Xinyu Wei$^{1,2}$ \hspace{0.4em}
  Jie Liang$^{2}$ \hspace{0.4em}
  Hui Zeng$^{2}$ \hspace{0.4em}
  Xindong Zhang$^{2}$ \hspace{0.4em}
  Lei Zhang$^{1,2\dagger}$ \\[6pt]
  \normalfont
  $^{1}$The Hong Kong Polytechnic University \quad
  $^{2}$OPPO Research Institute \\[2pt]
  \texttt{shuaizhengliu21@gmail.com},
  \texttt{han\_fangzhou@outlook.com},
  \texttt{jiarong.liao@outlook.com} \\
  \texttt{\{yukki.sun, ling-chen.sun, ruibin.li, allen.wei\}@connect.polyu.hk} \\
  \texttt{\{liangjie3, zenghui1, zhangxindong1\}@oppo.com}, \texttt{cslzhang@comp.polyu.edu.hk} \\
}

\begin{document}

\maketitle
{\makeatletter\renewcommand{\thefootnote}{}%
 \long\def\@makefntext#1{\noindent#1}%
 \footnotetext{$^{*}$Equal contribution.\\ $^{\dagger}$Corresponding author. This research is supported by the PolyU-OPPO Joint Innovative Research Center.}\makeatother}

\begin{abstract}
Professional image retouching is a sequential and reasoning-driven process. Photographers first analyze scene semantics, lighting structure, and depth cues to design a retouching plan,  and then progressively apply global tone grading and mask-guided local corrections based on the evolving visual outcome.  Recent MLLM-empowered retouching agents either predict global parameters or respond to user-provided retouching instructions. Although showing impressive results, they lack the capacity for autonomous sequential reasoning and fall short of fine-grained local control. 
We propose \textbf{AURA}, an \textbf{AU}tonomous \textbf{R}etouching \textbf{A}gent that emulates the workflow of expert photographers. Given an input photograph, AURA autonomously assesses the scene and proceeds progressively. At each step, it reasons about what to retouch, executes the adjustment, and feeds the result back as visual context for next-step reasoning, forming a fine-grained visual chain-of-thought that evolves with the image.
To support AURA, we contribute the first expert-annotated long-horizon retouching trajectory dataset, where expert photographers edit the input image from scratch with deliberate artistic intent. Based on this dataset, we train AURA in two stages: supervised fine-tuning to learn the retouching trajectory, followed by GRPO-retouching, an agentic reinforcement learning stage that optimizes for perceptual quality and tool accuracy. Our experiments demonstrate that AURA consistently outperforms existing methods in both quantitative metrics and user studies, enabling one-click professional retouching and democratizing masterpiece-quality retouching previously accessible only to skilled experts. The dataset, model, and code are publicly available at \url{https://github.com/PolyU-VCLab/AURA}.

\end{abstract}

\begin{figure}[t]
  \centering
  \includegraphics[width=\textwidth]{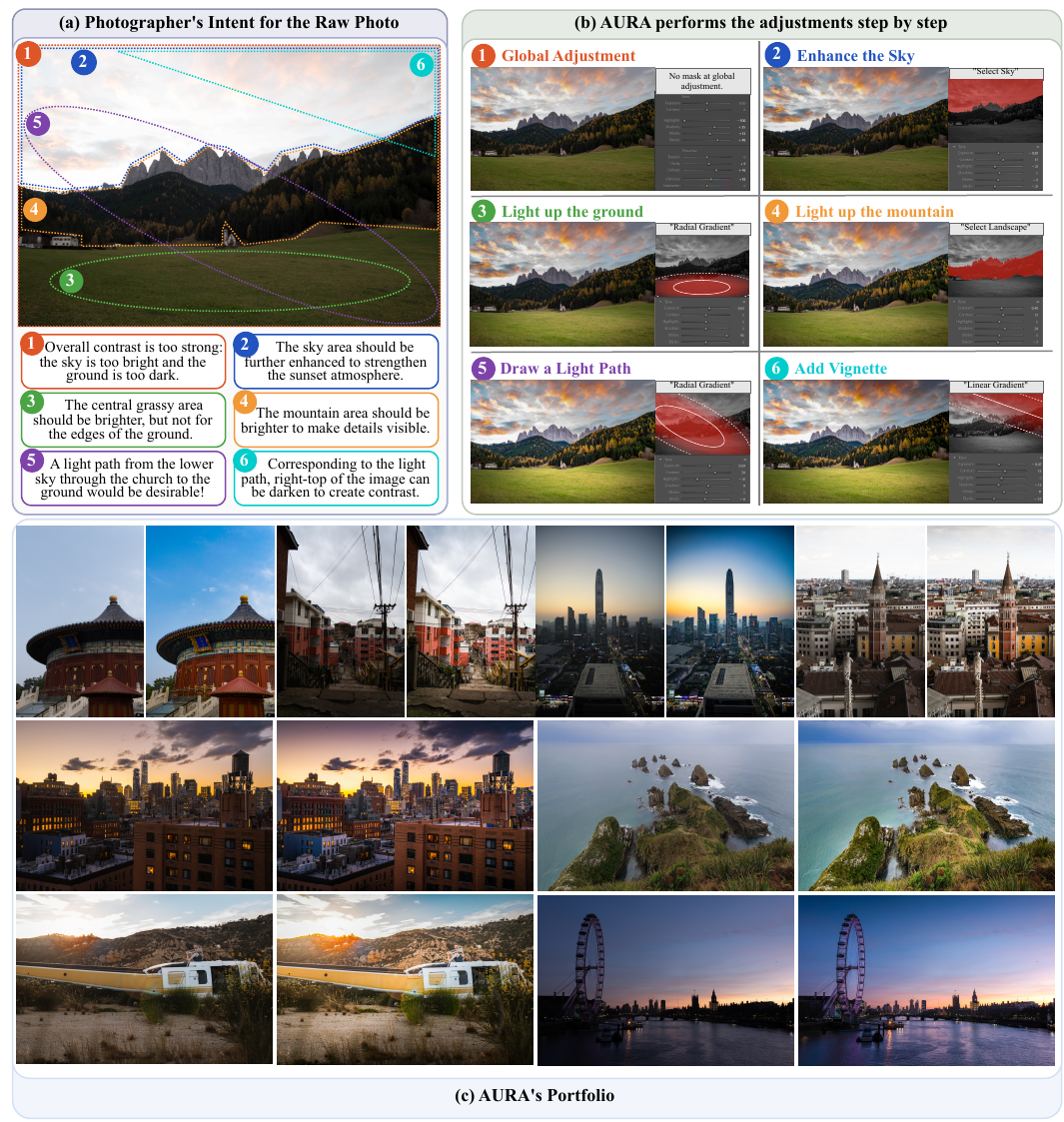}
  \vspace{-2mm}
  \caption{{(a) Professional retouching follows a scene-specific design logic implemented with local operations. For this photo, the photographer plans to enhance the sunset sky, brighten the central ground, and draw a light path through the church while darkening the opposite corner for contrast. (b)  AURA autonomously analyzes the scene to derive such a design plan, then executes it step by step by invoking Lightroom tools, from a global adjustment to local edits on semantic and non-semantic regions. (c) AURA's retouching results, which build a clear tonal hierarchy of light and shadow to make the subject stand out while preserving natural color, rather than a filter-like style shift.}}
  \label{fig:intro}
  \vspace{-2mm}
\end{figure}

\section{Introduction}
Image retouching \cite{fivek, gharbi2017deep,kim2024image,zeng2020learning,liang2021ppr10k} adjusts the tone and color of a given image, turning it into a visually compelling masterpiece. However, professional‑grade retouching typically requires the mastery of specialized tools, such as Lightroom \cite{lightroom2026} or Photoshop \cite{adobephotoshop}, along with dedicated artistic skills and significant time investment. To democratize this process, early works \cite{hu2018exposure, he2020conditional, zeng2020learning,yang2022adaint} learn to predict global editing parameters, but without explicit understanding of image content. More recent works \cite{lin2025jarvisart,lin2025jarvisevo, wu2026retouchiq, dutt2025monetgpt, yao2026photoagent} have leveraged MLLMs \cite{yang2024qwen2} to build retouching agents that invoke professional editing software such as Lightroom and GIMP \cite{GIMP}, translating visual understanding into editing operation parameters. These agents either reason over global editing parameters~\cite{dutt2025monetgpt,Chen2025PhotoArtAgentIP}, or translate user-specified directives into tool parameters to perform  adjustments~\cite{lin2025jarvisart,lin2025jarvisevo,wu2026retouchiq}. {Despite the impressive progress, these methods share an implicit view of retouching as color/style transformation. Global methods regress a single stylistic tone mapping, while instruction-based agents rely on user instructions to specify the desired color style.}

{In practice, professional retouching is not simply color transformation, but a hierarchical scene-aware decision-making process. Expert photographers begin by interpreting a scene's light distribution, spatial depth, and compositional structure to determine which elements to emphasize and suppress, and what tonal atmosphere the image should ultimately convey. They then evaluate the global tone and progressively reshape the illumination, redirect visual attention, and adjust the image regions. Every decision is grounded in explicit reasoning over the current visual state, evolving as the image transforms step by step. }
Among these decisions, region-level operations are particularly demanding. Each operation involves two coupled decisions: selecting a target region via a masking tool and  adjusting its tonal or color parameters. Critically, region selections extend well beyond semantic boundaries, guided not only by object identity but also by the distribution of light and the photographer's intent to direct visual attention. 
To realize their visual intent, retouchers employ a diverse toolkit, including radial gradients, linear gradients, brushes, and even compound masks, each with a graduated falloff that blends naturally into the surrounding scene. Figure~\ref{fig:intro}(a) shows a photographer’s practical retouching intent and workflow, revealing a sequential and flexible use of diverse tools to process different areas. This includes brightening the subject area and applying a radial gradient to reinforce the light path, thereby directing visual attention. Unfortunately, none of the existing methods \cite{lin2025jarvisart,lin2025jarvisevo,wu2026retouchiq, dutt2025monetgpt} can capture the hierarchical and spatially nuanced nature of a professional retouching workflow. 


We therefore propose \textbf{AURA}, an \textbf{AU}tonomous \textbf{R}etouching \textbf{A}gent mirroring the workflow of master photographers. Given only a photograph, AURA first analyzes the scene to form an overall retouching plan, then corrects global tonal deficiencies to establish a clean baseline, and finally refines local regions following the plan, deciding at each step which region to target and how to adjust it. This region-aware visual chain-of-thought enables fine-grained control that replicates professional-level deliberate editing. To achieve this goal, there are three core challenges to be addressed. \textbf{(C1) Long-horizon iterative visual reasoning}. Mimicking professional retouching requires the model to maintain coherent artistic intent across steps, assess the evolving visual outcome, and autonomously judge when the editing is complete — far beyond what single-pass or instruction-driven methods can support. \textbf{(C2) Diverse and non-semantic spatial localization}. Unlike object-level masks used by prior work, professional local adjustments are often defined by light paths, compositional geometry, and tonal transitions, implemented using spatially flexible selections, such as radial and linear gradients with continuous falloff. Enabling a model to autonomously reason about such regions remains an open problem. \textbf{(C3) Scarcity of expert-quality training data}. Existing retouching datasets typically lack expert trajectories. Annotating retouching trajectories of professional quality, accompanied by explicit artistic intent, is nontrivial. 

We address these challenges through a cohesive design. For \textbf{C1}, we present a photographic visual thinking mechanism, where the rendered image after each regional edit is re-ingested as visual context, grounding subsequent reasoning in direct visual evidence. AURA is first trained via supervised fine-tuning on expert trajectories to acquire the basic retouching behavior, then refined through an agentic reinforcement learning stage that optimizes for perceptual quality and tool-use accuracy. 
For \textbf{C2}, we design a structured Lightroom-compatible masking tool suite that encapsulates diverse region-specification primitives, enabling AURA to specify complex, composable regions through compact parameterized tool calls rather than raw mask outputs. For \textbf{C3}, we contribute the first expert-annotated long-horizon retouching trajectory dataset grounded in landscape photography scenarios, where professional retouchers perform sequential edits from scratch with each operation driven by explicit artistic intent. 
As a result, AURA learns to follow the professional retouching workflow (Figure~\ref{fig:intro}(b)), producing results that make the subject stand out through a clear tonal hierarchy while preserving natural color, rather than shifting the color style (Figure~\ref{fig:intro}(c)).

We summarize our contributions as follows. {First, we present AURA, an autonomous retouching agent that learns professional design logic and implements it through photographic visual thinking with flexible localization of both semantic and non-semantic regions.} Second, we establish the first expert-annotated long-horizon retouching trajectory dataset grounded in landscape photography, where each editing step is paired with the photographer's explicit artistic rationale. Third, experiments demonstrate that AURA consistently outperforms existing methods in quantitative metrics and user studies, enabling professional one-click retouching without any manual intervention.

\begin{figure}[!tbp]
  \centering
  \includegraphics[width=\textwidth]{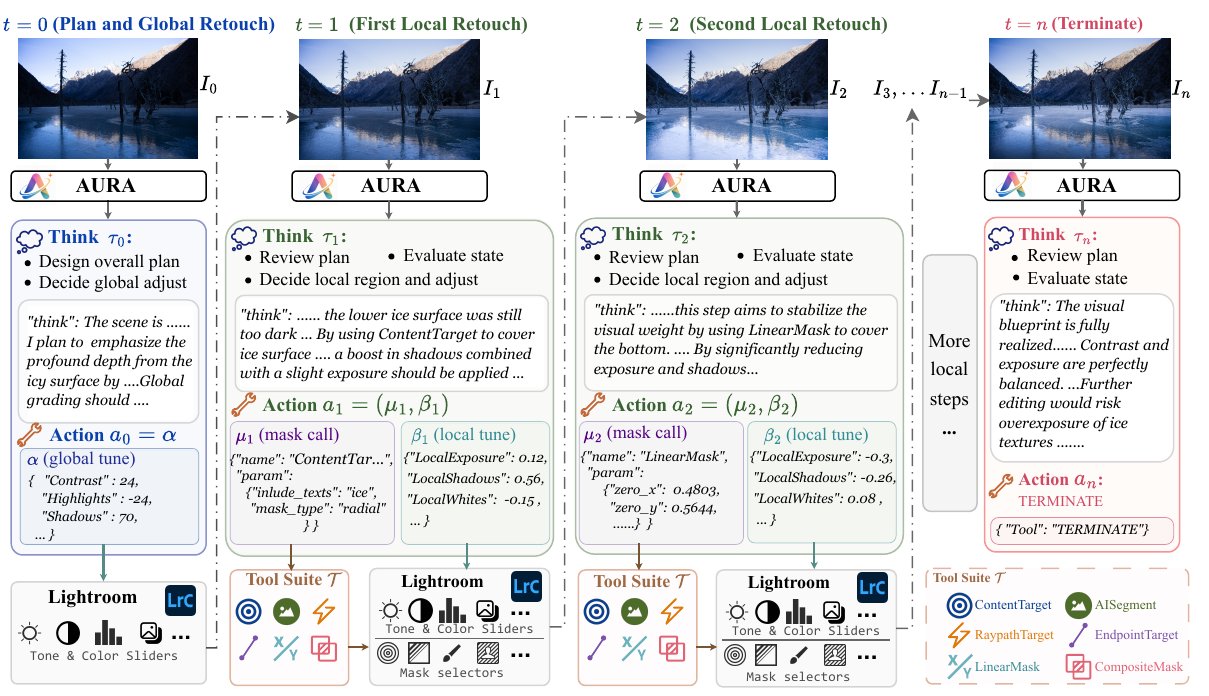}
  \vspace{-2mm}
  \caption{The overview of AURA, which mirrors the sequential process of expert retouching. At each step, AURA produces a reasoning text $\tau_{t}$ and a tool call action $a_{t}$. The first step establishes a global tonal baseline, and subsequent steps apply targeted regional edits until \texttt{TERMINATE} is emitted.}
  \label{fig:pipeline}
  \vspace{-5mm}
\end{figure}

\vspace{-3mm}
\section{Related Work}
\vspace{-2mm}
\textbf{Deep Image Retouching.}
Taking advantage of paired datasets such as MIT-Adobe5K~\cite{fivek} and PPR10K~\cite{liang2021ppr10k}, deep learning-based image retouching has achieved remarkable progress. Early methods mostly estimate intermediate parameters of assumed physical models, including sequential global color modulation~\cite{he2020conditional}, curve-based color mapping~\cite{song2021starenhancer, li2023flexicurve}, affine bilateral grids~\cite{gharbi2017deep, Lou_2025_ICCV}, and 3D look-up tables~\cite{zeng2020learning, yang2022adaint, yang2022seplut,conde2024nilut}. Recent methods such as DiffRetouch~\cite{duan2025diffretouch} leverage diffusion models to jointly regress the target image and the affine bilateral grid, capturing the distribution of expert-retouched styles. To account for regional content differences, subsequent works incorporate spatial weight maps~\cite{wang2021real} or bilateral grids~\cite{kim2024image, kim2025SVDLUT},  or directly learn local parametric filters~\cite{ouyang2023rsfnet}. In parallel, considering that expert retouching is a sequential decision-making process, reinforcement learning-based methods~\cite{hu2018exposure, kosugi2020unpaired} model each global editing step as an action within a Markov Decision Process. 
RetouchLLM~\cite{ye2025retouchllm} and MonetGPT~\cite{dutt2025monetgpt} demonstrate the potential of multimodal large language models (MLLMs) for autonomous retouching by generating executable code or orchestrating tool calls across sequential stages, yet both remain confined to global adjustments, leaving a gap relative to professional-grade editing quality. Pertouch~\cite{chang2026pertouch}, JarvisArt~\cite{lin2025jarvisart}, JarvisEvo~\cite{lin2025jarvisevo}, and RetouchIQ~\cite{wu2026retouchiq} formulate retouching as an instruction-based editing problem~\cite{wei2026tiif}. 
However, they are all reactive to user instructions rather than capable of making autonomous judgments, and their regional controllability is largely constrained by the semantic mask tools built into the underlying software. EyeControl~\cite{qin2026dotting} targets visual focus enhancement but still requires user clicks or strokes to specify the focus. To date, no method supports step-by-step visual reasoning over local operations, the reasoning capability that professional retouching demands, which is the goal of this work.

\textbf{Multimodal Chain-of-Thought Reasoning.}
Advances in MLLMs have demonstrated a paradigm shift toward integrated multimodal reasoning, broadly referred to as ``thinking with images''~\cite{thinkiamge}. Early works often crop task-relevant regions as input for reasoning. Among these methods, DeepEyes~\cite{zheng2025deepeyes}, Ground-R1~\cite{Cao2025GroundR1IG}, and Active-O3~\cite{Zhu2025ActiveO3EM} employ reinforcement learning (e.g., GRPO~\cite{Shao2024DeepSeekMathPT}) with tailored reward functions, whereas Chain-of-Focus~\cite{zhang2025chain}, PixelReasoner~\cite{wang2025pixel}, and VLM-R3~\cite{jiang2025vlm} employ cold-start SFT to equip models with structured reasoning formats, alleviating the burden on subsequent reinforcement learning. Beyond cropping, a richer class of methods endows models with active image manipulation. OpenThinkIMG~\cite{su2025openthinkimg} builds a tool-augmented agentic MLLM, whose toolset spans basic operations (e.g., crop, zoom-in, draw) and powerful external models such as SAM~\cite{kirillov2023segment} and GroundingDINO~\cite{liu2024grounding}. Thyme~\cite{zhang2025thyme} generates executable code to produce intermediate images within the reasoning loop. ReVPT~\cite{zhou2025reinforced} integrates a visual toolkit, including depth estimation and edge detection, to provide more visual information. DeepEyes v2~\cite{hong2025deepeyesv2} combines code execution and search together to acquire more visual information.

Our work follows the paradigm of multimodal chain-of-thought reasoning~\cite{thinkiamge, wang2024mrmllm, lin2025perceive}. Rather than applying generic visual tools, we build retouching-specific toolkits upon SAM 3~\cite{carion2025sam}, depth models~\cite{bochkovskii2024depth}, and luminance-based tonal zoning, enabling flexible selection of semantic and non-semantic regions tailored to professional retouching workflows. At each step, the model invokes Lightroom to execute the retouching operation and observes the updated image to decide the next action, instantiating a genuine step-by-step visual reasoning chain analogous to professional retouchers. 

\section{AURA: An Autonomous Retouching Agent}
\subsection{Framework Overview}
AURA mirrors the workflow of an expert photographer to transform a raw photograph into a professionally retouched output through a sequential process. This iterative reasoning process forms a visual chain of thought that co-evolves with the image, as illustrated in Figure~\ref{fig:pipeline}. We denote the raw input as $I_0$, our AURA model as $\Phi$, the Lightroom execution engine as $\mathcal{E}$, and the editing history up to step $t$ as $\mathcal{H}_t$. The model output at each step consists of a reasoning text $\tau_t$ followed by a tool call action $\mathbf{a}_t$. The specific content of $\tau_t$ and the form of $\mathbf{a}_t$ vary across steps and are detailed below.

At $t=0$, $\Phi$ receives $I_0$ and produces a reasoning text $\tau_0$ and a global tool call action $\mathbf{a}_0$. The reasoning text $\tau_0$ begins with a holistic reading of the scene, assessing its composition, light, depth, and tonal character to form an artistic intent. This intent specifies the desired mood, the regions carrying the most visual weight, and how each part of the scene should be treated. Grounded in this intent, AURA then diagnoses the tonal deficiencies of $I_0$ and determines a global adjustment that brings the image to a clean baseline aligned with the plan. Based on this reasoning, the tool call $\mathbf{a}_0$ encodes a structured set of global adjustment parameters $\boldsymbol{\alpha}$, covering all color and tonal sliders such as exposure, contrast, saturation, highlights, shadows, HSL, and others. The Lightroom execution engine $\mathcal{E}$ responds to $\mathbf{a}_0$ and produces the globally graded image $I_1 = \mathcal{E}(I_0, \mathbf{a}_0)$.

For each subsequent step $t \geq 1$, $\Phi$ receives the current visual state $I_t$ and the history $\mathcal{H}_t$, producing a reasoning text $\tau_t$ and a regional action $\mathbf{a}_t$. The reasoning text $\tau_t$ evaluates both the plan's fulfillment in $I_t$ and any residual visual anomalies, then identifies the next region for adjustment and prescribes the necessary local corrections. The action $\mathbf{a}_t$ contains two components: a spatial selection tool call $\boldsymbol{\mu}_t$ and local tuning parameters $\boldsymbol{\beta}_t$, i.e., $\mathbf{a}_t = (\boldsymbol{\mu}_t, \boldsymbol{\beta}_t)$. $\boldsymbol{\mu}_t$ invokes our tool suite $\mathcal{T}$, which provides six tools for region specification across semantic and non-semantic areas (detailed in Section~\ref{sec:tools}). $\mathcal{T}$ parses $\boldsymbol{\mu}_t$ and returns Lightroom-compatible mask parameters. $\boldsymbol{\beta}_t$ encodes the corresponding local tone and color adjustments. If the model judges that the image is complete at step $n$, it outputs \texttt{TERMINATE} and returns $I_n$ as the final result. Otherwise, the image is updated as
\begin{equation}
    I_{t+1} = \mathcal{E}(I_t,\,\mathbf{a}_t)
\end{equation}
and fed back as visual context for the next step. Let $\mathbf{a}_0 = \boldsymbol{\alpha}$. The full trajectory is
\begin{equation}
    I_0 \;\xrightarrow{\tau_0,\,\mathbf{a}_0}\; I_1 \;\xrightarrow{\tau_1,\,\mathbf{a}_1}\; 
    I_2 \;\xrightarrow{\tau_2,\,\mathbf{a}_2}\; \cdots 
    \;\xrightarrow{\texttt{TERMINATE}}\; I_n.
\end{equation}

\begin{figure}[!t]
  \centering
  \includegraphics[width=\textwidth]{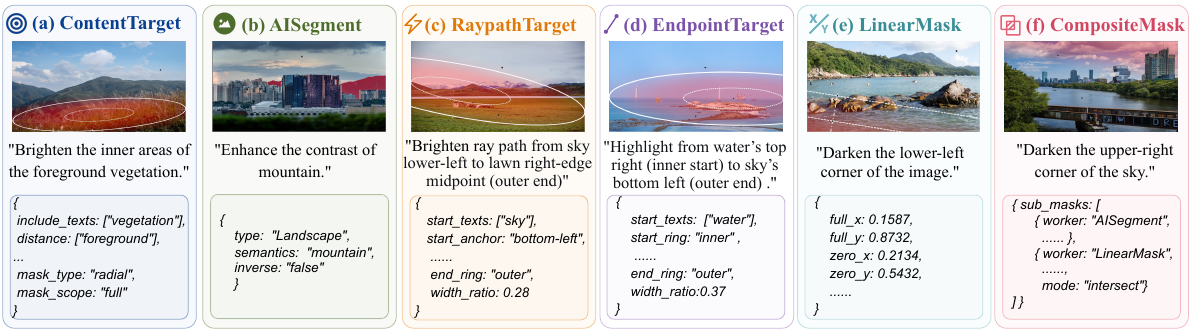}
  \vspace{-2mm}
  \caption{Overview of the masking tool suite $\mathcal{T}$. Each panel shows a representative edit: the source image with the resolved mask overlay (top), the reasoning intent (middle), and the emitted structured tool call (bottom).  The mask overlay encodes effect strength through opacity, with darker regions indicating stronger application. Full parameter schemas are provided in the \textbf{Appendix}.}
  \label{fig:tools}
  \vspace{-2mm}
\end{figure}

\subsection{Tool Development}
\label{sec:tools}
A fundamental challenge in local editing is the representation of spatial selections. A naive approach would have the model directly predict the raw mask parameters accepted by the Lightroom SDK, but this is infeasible for two reasons. First, professional retouching targets regions that are not well aligned with semantic categories, which are jointly defined by lighting, depth, and spatial position. Pretrained VLMs have limited priors for such regions. Second, raw Lightroom formats are fundamentally misaligned with visual reasoning. A radial gradient is parameterized by a rotation angle and ellipse bounding-box coordinates, and a brush stroke is encoded as a dense sequence of trajectory coordinates. Neither bears any resemblance to how a photographer thinks about a region, and the resulting token counts make training infeasible.

We therefore design a masking tool suite $\mathcal{T}$ that addresses both challenges. Instead of forcing the model to reason in raw Lightroom formats, $\mathcal{T}$ enables the model to emit high-level, interpretable tool calls and translates them into executable mask primitives. The suite comprises six tools organized into four selection types: \textbf{content-aware selection}, \textbf{anchor-based selection}, \textbf{geometric selection}, and \textbf{composition selection}. Figure~\ref{fig:tools} illustrates them with representative examples, showing the intended use case and part of the tool call format emitted by the model. Each tool can translate these parameters into Lightroom-compatible mask primitives, integrating visual models such as referring segmentation and depth estimation, together with luminance-based tonal zoning and geometric solvers as needed. Full parameter schema and implementation details are provided in the \textbf{Appendix}~\ref{app:Tool}.

\textbf{Content-aware Selection.}
\texttt{ContentTarget} handles regions jointly defined by semantics, lighting, depth, and spatial position. The model specifies the target using natural-language queries (\texttt{include\_texts}, \texttt{exclude\_texts}) and optional contextual attributes (\texttt{lighting}, \texttt{distance}, \texttt{position}). {The model also chooses which Lightroom mask tool to use via \texttt{mask\_type} (radial gradient, linear gradient, or brush). These inputs are resolved by a sequential intersection pipeline: a semantic mask is first obtained from SAM~3~\cite{carion2025sam} using the include/exclude queries, then optionally intersected with a depth layer from Depth~Pro~\cite{bochkovskii2024depth}, a lit/shadow partition obtained by luminance-based tonal zoning, and a positional crop}; the resulting binary mask is finally fitted to the selected Lightroom primitive by a dedicated geometric solver. As shown in Figure~\ref{fig:tools}(a), ``\textit{the inner areas of foreground vegetation}'' is selected with a radial gradient. For regions that align with a clear semantic category such as sky, water, or architecture, \texttt{AISegment} wraps Lightroom's native AI segmentation behind a simple category label, as shown in Figure~\ref{fig:tools}(b).

\textbf{Anchor-based Selection.}
\texttt{RaypathTarget} and \texttt{EndpointTarget} offer an elegant solution for regions lacking content identity such as a shaft of light (Figure~\ref{fig:tools}(c)) or a soft horizon transition (Figure~\ref{fig:tools}(d)). The key insight is that such regions can at least be defined by two natural-language reference points. Both tools accept two anchor descriptions plus a \texttt{width\_ratio} and resolve them to a Lightroom radial gradient ellipse, where the inner ring receives full adjustment strength and the effect decays toward the outer ring. \texttt{RaypathTarget} fixes the start anchor to the inner ring, suited for directional light paths (Figure~\ref{fig:tools}(c)). \texttt{EndpointTarget} allows either anchor to map to either ring, covering more general cases such as a horizon zone weighted toward one side (Figure~\ref{fig:tools}(d)).

\textbf{Geometric Selection.}
Not all edits require content understanding. Broad tonal sweeps such as darkening the sky, warming the lower third of the frame, or adding an edge vignette are defined purely by spatial geometry. \texttt{LinearMask} addresses this directly by specifying a linear gradient through two coordinate pairs: \texttt{(full\_x, full\_y)}, 
where the effect reaches 100\%, and \texttt{(zero\_x, zero\_y)}, where it falls to 0\%, as illustrated in Figure~\ref{fig:tools}(e).

\textbf{Composition.}
Real-world edits frequently target regions that no single primitive can capture. \texttt{CompositeMask} addresses this by combining the outputs of any subset of the above tools through boolean operations (\texttt{intersect}, \texttt{subtract}, \texttt{union}), specified as an ordered list of sub-masks. As shown in Figure~\ref{fig:tools}(f), intersecting a sky segmentation mask with a linear gradient confines the adjustment to the overexposed upper-right sky while leaving the architecture untouched.

\subsection{Training Data Construction}

\textbf{Dataset Collection and Expert Annotation.}
We collect raw photographs from professional photographers and amateurs, covering landscape, street, and still-life scenes. Portrait photography is deliberately excluded due to the strong cultural specificity of skin-tone aesthetics and associated privacy concerns. Unlike JarvisArt~\cite{lin2025jarvisart}, which synthesizes training pairs by 
applying preset combinations to raw images, or RetouchIQ~\cite{wu2026retouchiq}, which collects before-after pairs from real-world retouchers without structured annotation, we commission professional retouchers to edit each image from scratch under a controlled annotation protocol, producing trajectories grounded in explicit artistic intent.

{The annotation team consists of five senior visual-effects designers, each with over five years of photographic post-production experience, supervised by a senior visual director. All retouchers follow a shared standard operating procedure (SOP) that emphasizes natural color preservation, light--shadow organization, subject emphasis, and suppression of distracting regions. The SOP also groups images into five scene categories with distinct lighting and composition patterns, guiding scene-aware tonal and emphasis strategies. The director reviews all final edits under a unified acceptance standard and returns unsatisfactory ones for further adjustment.}

Retouchers follow the coarse-to-fine workflow that AURA is designed to emulate: global grading is applied first, followed by a sequence of local mask-based adjustments. For each local operation, retouchers record two fields alongside the mask: a concise \textit{region description} identifying the targeted area (e.g., 
``upper-left sky'', ``foreground rocks''), and an \textit{adjustment intent} stating the artistic motivation behind the edit (e.g., ``reduce visual weight of the bright sky corner to draw attention downward''). Upon completion, the full editing session is exported as a Lightroom preset file, serving as the input to the following action extraction and reasoning synthesis pipeline.

\textbf{Action Extraction and Intermediate Rendering.}
Each exported parameter file is parsed to extract the editing actions at every step. The global adjustment parameters are read directly as $\boldsymbol{\alpha}$. For each local operation, the Lightroom mask selector used by the retoucher (radial gradient, linear gradient, AI landscape, etc.) and the accompanying textual region description are jointly used to derive the corresponding tool call parameters for localization specification $\boldsymbol{\mu}_t$ by Gemini 3.0 Flash. The local adjustment parameters $\boldsymbol{\beta}_t$ are read directly from the exported file. To construct the image sequence, we invoke the Lightroom execution engine $\mathcal{E}$ incrementally: first applying only $\boldsymbol{\alpha}$ to $I_0$ to obtain $I_1$, then cumulatively adding each local operation to produce $I_2, \ldots, I_T$. This yields a complete sequence of rendered intermediate states aligned with the action sequence.

\textbf{Reasoning Label Synthesis.}
With the image sequence and action annotations in place, we synthesize the reasoning traces $\{\tau_t\}$ using Gemini 3.0 Flash in four passes. The first pass generates a preliminary blueprint by reverse‑engineering the retoucher's core design intent from the original image $I_{0}$, the globally adjusted image $I_{1}$, the final output $I_{T}$, and the ordered annotation list. This structured blueprint captures scene content, subject rationale, and overall retouch plan. The second pass generates the global reasoning $\tau_0$ from the raw and globally adjusted images along with the global adjustment parameters. The third pass produces step-level reasoning $\tau_t$ ($t \geq 1$) from the local image pair, mask overlay visualization, tool call specification, and accumulated editing context. The fourth pass yields the termination reasoning $\tau_T^{\text{stop}}$ from the original image, the final output, and the complete editing history. Combining all above components gives the complete training trajectory:
\begin{equation}
    \left(I_0,\;\tau_0,\;\boldsymbol{\alpha},\;I_1,\;\tau_1,\;
    \mathbf{a}_1,\;I_2,\;\ldots,\;I_T,\;\tau_T^{\text{stop}}\right).
\end{equation}

Details of the prompt templates and synthesis procedure, as well as a complete five-step sample trajectory, are provided in the \textbf{Appendix}~\ref{app:Label_detail}.

\subsection{Training}

Training AURA proceeds in two stages. The first stage uses supervised fine-tuning to equip the model with the basic structure of a retouching trajectory. The second stage uses reinforcement learning (RL) to push beyond imitation, rewarding the model for perceptual quality and reliable tool use.

\textbf{Stage 1: Supervised Fine-Tuning.}
We initialize $\Phi$ by fine-tuning on expert trajectories from our dataset $\mathcal{D}$. Each trajectory is a complete sequence $(I_0,\, \tau_0,\, \mathbf{a}_0,\, I_1,\, \tau_1,\, \mathbf{a}_1,\, \ldots,\, I_T)$ annotated by professional retouchers with explicit artistic intent at each step. The model is trained with a standard next-token prediction objective over both the reasoning text $\tau_t$ and the structured action outputs $\mathbf{a}_t$, conditioned on the rendered image $I_t$ and history $\mathcal{H}_t$:
\begin{equation}
    \mathcal{L}_{\text{SFT}} = -\sum_{(I_0, \ldots, I_T)\,\in\,\mathcal{D}}\; \sum_{t=0}^{T} \log P_\Phi\!\left(\tau_t, \mathbf{a}_t \mid I_t, \mathcal{H}_t\right).
\end{equation}
This stage gives the model a grounded understanding of the coarse-to-fine editing structure and a functional ability to invoke masking tools with valid parameters.

\textbf{Stage 2: GRPO-based Reinforcement Learning.}
We further refine $\Phi$ using GRPO~\cite{Shao2024DeepSeekMathPT}, an online RL algorithm that estimates advantages by comparing rollouts within a sampled group. For each input image $I_0$, the model generates $G$ independent trajectory rollouts. The advantage of each rollout is computed relative to the group mean reward, and the policy is updated to increase the likelihood of higher-reward trajectories.

The reward assigned to each trajectory has three components.
A \textit{global reward} $r_{\text{global}}$ measures how close $I_1$ (i.e., the image after global grading) is to the expert reference, reflecting the principle that a well-graded tonal foundation is the prerequisite for effective local editing.
A \textit{final reward} $r_{\text{final}}$ measures the same for $I_T$ (i.e., the image at termination), reflecting the overall retouching outcome.
A \textit{penalty} $p$ discourages ill-formatted outputs and unterminated trajectories.
The total reward is:
\begin{equation}
    r = \lambda\, r_{\text{global}}(I_1) + (1 - \lambda)\, r_{\text{final}}(I_T) - p,
\end{equation}
where $\lambda \in (0,1)$ balances the two fidelity terms; trajectories with non-executable actions (e.g., out-of-range parameters) receive $r = -1$.
\section{Experiments}
\subsection{Experiment Settings}
\textbf{Datasets.}
We introduce \textsc{AURA-5K}, a dataset of 5{,}200 high-resolution images paired with professional retouching sequences.
To ensure broad coverage of real-world photographic content, source images are licensed from both professional photographers and photography enthusiasts, encompassing landscape, cityscape, street photography, and still life. Landscapes and cityscapes predominate in the collection, as such images typically feature spatially distinct regions under varied lighting conditions that call for longer and more elaborate sequences of local adjustments, making them especially well-suited for evaluating multi-step retouching.
All retouching sequences are annotated by professional retouchers, who begin with a global color grading step and then apply a series of local region adjustments via layer masks, yielding trajectories that range from 2 to 9 steps, with most centered around 4 and 5.
We hold out 200 images for testing and use the remaining 5{,}000 for training. Detailed dataset statistics and data samples are provided in \textbf{Appendix}~\ref{app:Dataset}.

\textbf{Implementation Details.}
Our system builds upon Qwen2.5-VL-7B-Instruct~\cite{yang2024qwen2} and is trained in two stages.
In the first stage, we perform supervised fine-tuning on 5000 Visual Chain-of-Thought (Visual CoT) annotated samples, where each example includes a structured reasoning trace that explicitly decomposes the retouching decisions into a sequence of interpretable planning steps before generating adjustment parameters.
We train for 3 epochs with a learning rate of 1e-5 and a batch size of 8 on 8 A100 GPUs.
In the second stage, we apply GRPO training for 300 steps on 16 A100 (80GB) GPUs, with batch size 8, learning rate 1e-6, and 8 generated responses per query.
All editing operations are executed through Adobe Lightroom~\cite{lightroom2026}.

\textbf{Baselines.}
We compare AURA against two categories of methods.
The first category consists of end-to-end retouching models trained on paired image data.
We include 3D-LUT~\cite{zeng2020learning}, a representative method that learns a global color transformation, and RSFNet~\cite{ouyang2023rsfnet}, which goes beyond global edits by generating pixel-level attention maps through region-specific filters to support spatially localized retouching. Both methods are retrained from scratch on our training split using their official codebases to ensure a fair comparison.
The second category consists of MLLM-based agents that orchestrate
professional editing software, yielding lossless and detail-preserving results, including MonetGPT~\cite{dutt2025monetgpt}, JarvisArt~\cite{lin2025jarvisart}, and JarvisEvo~\cite{lin2025jarvisevo}. 
While AURA operates fully autonomously without user input, JarvisArt and JarvisEvo require explicit instructions to guide the editing process. To reflect a realistic scenario where ordinary users are unlikely to articulate specific retouching goals, we provide both with the uniform prompt \textit{``make this photo beautiful''} across all evaluations.

\textbf{Evaluation Metrics.}
We evaluate all methods using five complementary metrics.
\textbf{PSNR} measures pixel-level fidelity between the retouched output and the professional reference.
\textbf{SSIM}~\cite{1284395} captures structural similarity, and \textbf{LPIPS}~\cite{zhang2018unreasonable} measures perceptual distance using deep features; together they provide a more holistic view of perceived quality than PSNR alone.
\textbf{Histogram Intersection}~\cite{hu2018exposure} is computed independently over the contrast, luminance, and color saturation channels and then averaged, measuring how closely the tonal and color distribution of the output matches that of the reference.
\textbf{$\Delta E^*$} is the color difference in the perceptually uniform CIELAB color space~\cite{backhaus1998color}, which provides a direct measure of color accuracy where lower values indicate better performance.

\subsection{Comparisons}
\begin{figure}[!t]
\centering
\begin{minipage}[t]{0.56\linewidth}
\vspace{0pt}\centering
\captionof{table}{Quantitative comparison on \textsc{AURA-5K}. Best in \textbf{bold}, second-best \underline{underlined}.}
\label{tab:quantitative}
\renewcommand{\arraystretch}{1.3}
\resizebox{\linewidth}{!}{%
\begin{tabular}{lccccc}
\toprule
Method & PSNR$\uparrow$ & SSIM$\uparrow$ & LPIPS$\downarrow$ & Hist.$\uparrow$ & $\Delta E^*\downarrow$ \\
\midrule
3D-LUT~\cite{zeng2020learning}      & 21.01 & 0.8692 & 0.1043 & 0.7188 & 20.17 \\
RSFNet~\cite{ouyang2023rsfnet}      & \textbf{22.45} & \textbf{0.9019} & \underline{0.0752} & \underline{0.8192} & \underline{16.82} \\
MonetGPT~\cite{dutt2025monetgpt}    & 19.89 & 0.8492 & 0.1183 & 0.7213 & 21.87 \\
JarvisArt~\cite{lin2025jarvisart}   & 18.29 & 0.8238 & 0.1784 & 0.7074 & 28.06 \\
JarvisEvo~\cite{lin2025jarvisevo}   & 20.12 & 0.8695 & 0.1178 & 0.7434 & 22.17 \\
\midrule
\rowcolor{gray!20}
AURA (Ours)                         & \underline{22.38} & \underline{0.8903} & \textbf{0.0751} & \textbf{0.8203} & \textbf{16.63} \\
\bottomrule
\end{tabular}}
\end{minipage}\hfill
\begin{minipage}[t]{0.41\linewidth}
\vspace{0pt}\centering
\includegraphics[width=\linewidth]{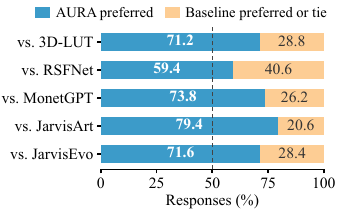}
\vspace{-6mm}
\caption{User study (100 images, 30 participants). Only explicit AURA choices are counted as wins.}
\label{fig:user_study}
\end{minipage}
\vspace{-4mm}
\end{figure}

\begin{figure}[!tbp]
  \centering
  \includegraphics[width=\textwidth]{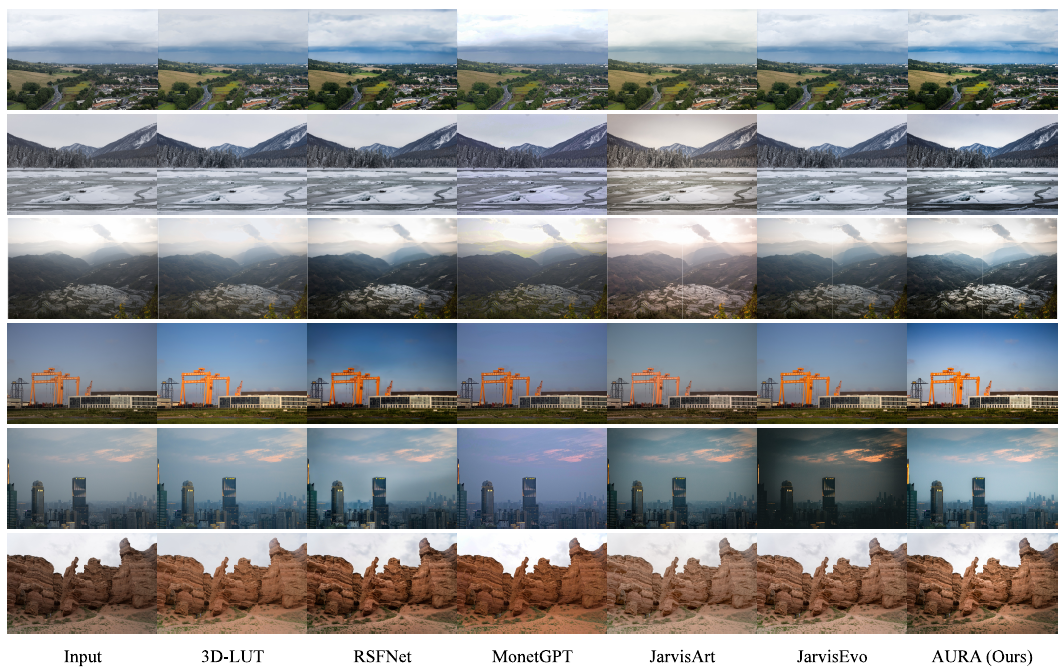}
  \vspace{-3mm}
  \caption{Qualitative comparisons. Compared to other methods, our results achieve faithful color reproduction with enhanced luminosity, highlighting the most striking elements of the scene.}
  \label{fig:qualitative comparison}
  \vspace{-4mm}
\end{figure}

\textbf{Quantitative Comparisons}.
Quantitative results on \textsc{AURA-5K} demonstrate that AURA achieves the best overall performance among MLLM agent-based retouching methods, and leads in perceptual and color-consistency metrics across all comparisons. MonetGPT is limited to global color adjustment and struggles with complex local editing demands. JarvisArt and JarvisEvo rely on vague prompts such as \textit{``make this photo beautiful''}, lacking strong content analysis and adaptive decision-making. Although JarvisEvo occasionally supports two-round editing, its operations remain predominantly global, collapsing local intents into a single global transformation.
Among CNN-based methods, RSFNet incorporates explicit region attention for more direct local modeling; combined with learnable common patterns in the dataset (e.g., darkening border regions), it achieves the best results on pixel- and structure-fidelity metrics (PSNR and SSIM), with AURA a close second on both. Overall, AURA exhibits a more balanced and robust performance, leading in perceptual quality (LPIPS), tonal distribution (Hist.), and color accuracy ($\Delta E^*$).

\textbf{User Study}.
{Fixed-reference metrics cannot fully capture the subjective nature of retouching, so we complement them with a pairwise perceptual study. For each of the 100 test images, AURA is paired with each of the five baselines, and all 30 participants rate every pair (15{,}000 judgments in total). Each trial shows the original photograph and the two outputs with randomized order and left--right placement, and the study is split into ten 50-trial blocks with mandatory breaks. Participants can choose AURA, the baseline, or \emph{no preference}. Figure~\ref{fig:user_study} counts only explicit AURA choices as wins, which gives a conservative estimate. AURA is preferred in 59.4\%--79.4\% of responses, exceeding 50\% against each baseline. Most baselines mainly produce global color changes, whereas RSFNet, retrained on \textsc{AURA-5K}, learns some salient local effects and is thus the most competitive competitor, with more ties with AURA and a narrower margin.}

\textbf{Stronger Prompts for Baselines}.
{We further test whether stronger prompts improve JarvisArt and JarvisEvo. V1 uses one detailed prompt for all images that describes AURA's objective: \textit{``Professionally retouch this photo while preserving natural color, emphasizing the main subject area, improving light-shadow structure, and avoiding over-saturated or filter-like color shifts.''} V2 uses an image-specific retouching plan generated by a frozen Qwen2.5-VL-7B. Under V1, both baselines still apply few masks with weak effects. JarvisArt uses a single mask, mostly a built-in semantic one, in 124 of 200 images, and JarvisEvo uses one or two masks in 101 images. In contrast, AURA-5K trajectories typically use 3--6 intent-driven masks. Under V2, JarvisArt repeats the same parameters without stopping in 35 images, and JarvisEvo invokes masks in only 25. Stronger prompts alone cannot substitute for scene-aware regional design.}

\textbf{Qualitative Comparisons}.
Figure~\ref{fig:qualitative comparison} presents side-by-side comparisons on representative test images.
MonetGPT operates only globally, producing flat, uniformly toned results that lack the tonal depth of professional edits.
JarvisArt and JarvisEvo also default to global adjustments under the generic prompt. They do not decompose the scene into regions and thus miss opportunities to selectively brighten a foreground subject, deepen a background sky, or add local contrast that draws the eye.
RSFNet produces more spatially differentiated outputs, as its region-specific filters learn to suppress luminance in peripheral areas.
However, its hard region boundaries often cause visible artifacts and abrupt transitions between adjusted and unadjusted areas, as shown in the third and fourth rows of Figure~\ref{fig:qualitative comparison}.
In contrast, AURA uses Lightroom's gradient masks to apply adjustments with smooth, photographer-style feathering. By orchestrating multiple such adjustments in concert with the scene's existing light and compositional structure, AURA produces outputs that feel deliberately crafted rather than algorithmically processed. Our results preserve color fidelity close to the original scene while adding a greater sense of luminosity that draws attention to the most compelling parts of the photograph. More visual comparisons are provided in \textbf{Appendix}~\ref{app:more_result}.

\subsection{Ablation Study}
\begin{wraptable}{r}{0.52\linewidth}
\centering
\vspace{-3mm}
\caption{Ablation study on \textsc{AURA-5K}.}
\label{tab:ablation}

\resizebox{\linewidth}{!}{%
\begin{tabular}{lccccc}
\toprule
Variant & PSNR$\uparrow$ & SSIM$\uparrow$ & LPIPS$\downarrow$ & Hist.$\uparrow$ & $\Delta E^*\downarrow$ \\
\midrule
Text-CoT only       & 21.47 & 0.8814 & 0.0824 & 0.7950 & 19.02 \\
SFT only            & 22.16 & 0.8827 & 0.0774 & 0.8170 & 16.98 \\
\midrule
\rowcolor{gray!20}
Full Model (AURA)   & \textbf{22.38} & \textbf{0.8903} & \textbf{0.0751} & \textbf{0.8203} & \textbf{16.63} \\
\bottomrule
\end{tabular}}
\vspace{-1.0em}
\end{wraptable}
We ablate two key design choices of AURA in Table~\ref{tab:ablation}. \textbf{(i) Text-CoT only} replaces Visual CoT with a text-only chain-of-thought that generates all editing parameters in a single forward pass, covering design intent and global color analysis (\emph{e.g.}, exposure, white balance, tonal distribution). This variant suffers the most pronounced drop, exposing the core limitation of open-loop prediction: without rendered intermediate images, the model cannot perceive how earlier edits alter subsequent conditions, causing errors to compound across steps. High-level textual reasoning cannot substitute for the direct visual evidence that partially-edited images provide.

\textbf{(ii) SFT only} trains exclusively via supervised fine-tuning on Visual CoT demonstrations. It performs close to the full model but falls slightly behind. SFT serves as the foundation, providing the agent with a strong initialization for multi-turn retouching. Building on this, the RL stage samples rollouts and uses reward feedback to suppress the probability of low-quality editing trajectories, further improving overall performance.

\vspace{4.5mm}
\section{Conclusion}
We presented AURA, an autonomous retouching agent that emulates the deliberate, hierarchical workflow of professional photographers—perceiving scene semantics, reasoning about aesthetic intent, and executing spatially precise, light-aware edits across diverse compositional regions.
By closing the loop between visual observation and editing decision, AURA moves beyond single-pass parameter prediction toward genuine visual reasoning grounded in intermediate rendering feedback.
Beyond professional use, AURA also democratizes high-quality retouching, enabling casual photographers to achieve expert-level results with minimal effort.
To support this direction, we established \textbf{AURA-5K}, the \textbf{first} retouching dataset featuring expert-annotated long-horizon trajectories with richly structured local operations, providing a rigorous benchmark for evaluating step-wise editing behavior.
We hope that AURA will inspire future collaborative editing agents that bridge automated tools and human artistic expertise.

\textbf{Limitations.}
Despite its promising results, AURA depends on external vision models for region grounding, creating an error cascade where inaccuracies propagate into local editing and misalign edits with the intended region. This issue is worsened by complex lighting, fine details, or vague language. A key future direction is to internalize region grounding within the agent, enabling end-to-end training of semantic understanding and editing policy under a unified objective.

\newpage
\bibliographystyle{plain}
\bibliography{main}

\newpage
\section*{Appendices}
This appendix includes the following sections:

\begin{itemize}

    \item Sec.~\ref{app:Tool} Details of Tool Development.
    \begin{itemize}
        \item ContentTarget.
        \item AISegment.
        \item RaypathTarget.
        \item EndpointTarget.
        \item LinearMask.
        \item CompositeMask
    \end{itemize}

    \item Sec.~\ref{app:Label_detail} Details of Data Construction.
    \begin{itemize}
        \item Details of Action Extraction.
        \item Details of Reasoning Label Synthesis.
        \item Samples of Data Trajectory.
    \end{itemize}
    
    \item Sec.~\ref{app:method_detials}  Details of Reward Calculation.

    \item Sec.~\ref{app:Dataset} Details of AURA-5K Dataset.
    \begin{itemize}
        \item Data Samples.
        \item Retouching Turns Distribution.

    \end{itemize}
    
    \item Sec.~\ref{app:more_result} Additional Experimental Results.
    \begin{itemize}
        \item More Visual Comparisons.
    \end{itemize}

\end{itemize}

\appendix

\section{ Additional Details of Tool Development}
\label{app:Tool}
\subsection{ContentTarget}
\texttt{ContentTarget} handles regions jointly defined by semantics, lighting, depth, and spatial position, where the model specifies targets via natural-language queries (\texttt{include\_texts}, \texttt{exclude\_texts}) and optional contextual attributes (\texttt{lighting}, \texttt{distance}, \texttt{position}), and selects a Lightroom mask type (\texttt{mask\_type}) accordingly.

\noindent\textbf{Schema.}

The schema overview and specific parameters are explained as follows.

\begin{tcolorbox}[
    enhanced,
    colback=gray!5,
    colframe=gray!50,
    boxrule=0.5pt,
    arc=2mm,
    left=5pt, right=5pt, top=5pt, bottom=5pt,
    title={\textbf{Schema Definition}},
    fonttitle=\small\sffamily,
    coltitle=black,
    colbacktitle=gray!30,
    drop fuzzy shadow=black!10,
]

\begin{lstlisting}[language=json]
{
  "include_texts":  ["string", ...],
  "exclude_texts":  ["string", ...],  // optional
  "lighting":       "lit | dark",     // optional
  "distance":       "foreground | midground | background",
                    // optional; string or list
  "position":       "top | bottom | upper_half | lower_half | left | right
                     | image_right | image_left | image_center | ridge
                     | image_upper_half | image_lower_half | image_surrounding",
                    // optional; string or list
  "mask_type":      "radial | linear | brush",
  "radial_scope":   "core | full | main",
                    // optional; only when mask_type = radial
  "inverse":        "false"
                    // optional; bool, default false
}
\end{lstlisting}

\end{tcolorbox}

\texttt{include\_texts} and \texttt{exclude\_texts} accept one or more natural-language phrases that jointly define the semantic content of the target region: the former specifies what should be included, and the latter selects everything outside the named concepts. Either field may be used alone.

\texttt{lighting} narrows the region to either the illuminated face (\texttt{lit}) or the shadowed face (\texttt{dark}) of the matched content, allowing the model to isolate, for example, the sunlit side of a rock formation independently of its shadow.

\texttt{distance} constrains the selection by depth layer (\texttt{foreground}, \texttt{midground}, or \texttt{background}), and multiple values may be combined.

\texttt{position} further restricts the spatial extent of the matched region. Values prefixed with \texttt{image\_} (e.g., \texttt{image\_left}, \texttt{image\_upper\_half}) refer to absolute quadrants of the full frame, whereas unprefixed values (e.g., \texttt{left}, \texttt{top}) denote relative sub-parts \emph{within} the region already determined by the semantic and depth attributes above—enabling, for instance, the left portion of the midground vegetation.

\texttt{mask\_type} specifies which Lightroom mask selector is used to cover the identified region: \texttt{radial} for a radial gradient ellipse, \texttt{linear} for a directional gradient, and \texttt{brush} for a freeform stroke.

\texttt{radial\_scope} controls the sizing of the radial gradient relative to the identified mask when \texttt{mask\_type} is \texttt{radial}. Even for an identical semantic mask, different scope values produce meaningfully different editing effects because they govern both the spatial extent of the adjustment and the opacity falloff profile. \texttt{main} sizes the inner ring to cover approximately 75\% of the mask, appropriate when the intent is to affect the principal subject of the region while allowing a natural fade toward its boundary. \texttt{core} sizes the inner ring to match the mask exactly, placing the full-strength adjustment at the center of mass and letting the effect decay outward beyond the region—suitable for edits conceived as centered on the target rather than confined to it. \texttt{full} sizes the outer ring to lie just within the mask boundary, so the entire decay range of the gradient is absorbed inside the region—appropriate when the goal is to fill the interior of the target uniformly.

Finally, \texttt{inverse} flips the resolved mask, applying the adjustment to all areas outside the identified region.

To illustrate how these parameters compose in practice, we provide three representative examples below, each corresponding to a region description a retoucher might articulate and the \texttt{ContentTarget} call it maps to.

\vspace{4pt}
\noindent
\begin{minipage}[t]{0.32\textwidth}
\begin{tcolorbox}[
    enhanced, equal height group=ct_ex,
    colback=teal!3, colframe=teal!40, boxrule=0.5pt, arc=2mm,
    left=4pt, right=4pt, top=4pt, bottom=4pt,
    title={\small\textit{``The main body of sunlit foreground vegetation''}},
    fonttitle=\small\sffamily, coltitle=black, colbacktitle=teal!12,
]
\begin{lstlisting}[language=json, basicstyle=\ttfamily\tiny]
{
  "include_texts": ["vegetation"],
  "lighting": "lit",
  "distance": "foreground",
  "mask_type": "radial",
  "radial_scope": "main"
}
\end{lstlisting}
\end{tcolorbox}
\end{minipage}\hfill
\begin{minipage}[t]{0.32\textwidth}
\begin{tcolorbox}[
    enhanced, equal height group=ct_ex,
    colback=teal!3, colframe=teal!40, boxrule=0.5pt, arc=2mm,
    left=4pt, right=4pt, top=4pt, bottom=4pt,
    title={\small\textit{``The interior region excluding the sky and water surfaces''}},
    fonttitle=\small\sffamily, coltitle=black, colbacktitle=teal!12,
]
\begin{lstlisting}[language=json, basicstyle=\ttfamily\tiny]
{
  "exclude_texts": ["sky", "water"],
  "mask_type": "radial",
  "radial_scope": "full"
}
\end{lstlisting}
\end{tcolorbox}
\end{minipage}\hfill
\begin{minipage}[t]{0.32\textwidth}
\begin{tcolorbox}[
    enhanced, equal height group=ct_ex,
    colback=teal!3, colframe=teal!40, boxrule=0.5pt, arc=2mm,
    left=4pt, right=4pt, top=4pt, bottom=4pt,
    title={\small\textit{``The area outside the surrounding region centered on the background mountains''}},
    fonttitle=\small\sffamily, coltitle=black, colbacktitle=teal!12,
]
\begin{lstlisting}[language=json, basicstyle=\ttfamily\tiny]
{
  "include_texts": ["mountain"],
  "distance": "background",
  "mask_type": "radial",
  "radial_scope": "core",
  "inverse": "True"
}
\end{lstlisting}
\end{tcolorbox}
\end{minipage}
\vspace{4pt}

\noindent\textbf{Implementation.}

\texttt{ContentTarget} resolves the target region through a sequential intersection pipeline. The semantic mask is first obtained by querying \textbf{SAM3} with each entry in \texttt{include\_texts} and \texttt{exclude\_texts}, taking their union and difference respectively. If \texttt{distance} is specified, a depth map is estimated by \textbf{DepthPro} and partitioned into foreground, midground, and background layers. If \texttt{lighting} is specified, a shading model separates lit and dark surfaces. If \texttt{position} is specified, a geometric crop is applied either over the full frame (\texttt{image\_*} variants) or within the bounding box of the current mask. The resulting masks are intersected in order, and the final binary mask is fitted to Lightroom-compatible parameters via a radial gradient, linear gradient, or brush stroke solver according to \texttt{mask\_type}.

\subsection{AISegment}\label{app:AISegment}

\texttt{AISegment} wraps Lightroom's native AI segmentation behind a simple category label, designed for regions that align with a clear semantic category such as sky, water, or architecture.

\begin{tcolorbox}[
    enhanced,
    colback=gray!5,
    colframe=gray!50,
    boxrule=0.5pt,
    arc=2mm,
    left=5pt, right=5pt, top=5pt, bottom=5pt,
    title={\textbf{Schema Definition}},
    fonttitle=\small\sffamily,
    coltitle=black,
    colbacktitle=gray!30,
    drop fuzzy shadow=black!10,
]

\begin{lstlisting}[language=json]
// Mode 1: landscape semantics
{
  "segment_type": "landscape",
  "semantics":    ["Sky", "Water", ...],  // Lightroom AI landscape categories
  "inverse":      false                   // optional; bool, default false
}

// Mode 2: people
{
  "segment_type": "people",
  "inverse":      false                   // optional; bool, default false
}
\end{lstlisting}

\end{tcolorbox}

\texttt{segment\_type} selects the operating mode. In \texttt{landscape} mode, \texttt{semantics} accepts one or more category labels from Lightroom's built-in AI landscape segmentation: \texttt{Sky}, \texttt{Water}, \texttt{Architecture}, \texttt{Natural Ground}, \texttt{Mountain}, and \texttt{Artificial Ground}. The \texttt{people} mode invokes Lightroom's subject detection and requires no additional parameters. \texttt{inverse} optionally inverts the resolved mask.

Representative examples of \texttt{AISegment} calls are shown below.

\vspace{4pt}
\noindent
\begin{minipage}[t]{0.32\textwidth}
\begin{tcolorbox}[enhanced, equal height group=ai_ex,
    colback=teal!3, colframe=teal!40, boxrule=0.5pt, arc=2mm,
    left=4pt, right=4pt, top=4pt, bottom=4pt,
    title={\small\textit{``Sky only''}},
    fonttitle=\small\sffamily, coltitle=black, colbacktitle=teal!12]
\begin{lstlisting}[language=json, basicstyle=\ttfamily\tiny]
{
  "segment_type": "landscape",
  "semantics": ["Sky"]
}
\end{lstlisting}
\end{tcolorbox}
\end{minipage}\hfill
\begin{minipage}[t]{0.32\textwidth}
\begin{tcolorbox}[enhanced, equal height group=ai_ex,
    colback=teal!3, colframe=teal!40, boxrule=0.5pt, arc=2mm,
    left=4pt, right=4pt, top=4pt, bottom=4pt,
    title={\small\textit{``Sky and water together''}},
    fonttitle=\small\sffamily, coltitle=black, colbacktitle=teal!12]
\begin{lstlisting}[language=json, basicstyle=\ttfamily\tiny]
{
  "segment_type": "landscape",
  "semantics": ["Sky", "Water"]
}
\end{lstlisting}
\end{tcolorbox}
\end{minipage}\hfill
\begin{minipage}[t]{0.32\textwidth}
\begin{tcolorbox}[enhanced, equal height group=ai_ex,
    colback=teal!3, colframe=teal!40, boxrule=0.5pt, arc=2mm,
    left=4pt, right=4pt, top=4pt, bottom=4pt,
    title={\small\textit{``Portrait subject''}},
    fonttitle=\small\sffamily, coltitle=black, colbacktitle=teal!12]
\begin{lstlisting}[language=json, basicstyle=\ttfamily\tiny]
{
  "segment_type": "people"
}
\end{lstlisting}
\end{tcolorbox}
\end{minipage}
\vspace{2pt}

\noindent\textbf{Implementation.}
\texttt{AISegment} requires no model inference beyond Lightroom's built-in AI engine. In \texttt{landscape} mode, each entry in \texttt{semantics} is mapped to the corresponding Lightroom AI landscape category identifier and passed directly to the Lightroom mask API, which returns the segmentation result. In \texttt{people} mode, Lightroom's native subject detection is invoked without any additional parameters. The resolved mask is optionally inverted via \texttt{inverse} and returned as Lightroom-compatible \texttt{CorrectionMasks} parameters.

\subsection{RaypathTarget}\label{app:RaypathTarget}

\texttt{RaypathTarget} resolves regions that lack content identity—such as a shaft of light—by accepting two natural-language anchor descriptions and a \texttt{width\_ratio}. The start anchor is fixed to the inner ring of the resolved radial gradient ellipse, which makes the tool well suited for directional light paths.

\begin{tcolorbox}[
    enhanced,
    colback=gray!5,
    colframe=gray!50,
    boxrule=0.5pt,
    arc=2mm,
    left=5pt, right=5pt, top=5pt, bottom=5pt,
    title={\textbf{Schema Definition}},
    fonttitle=\small\sffamily,
    coltitle=black,
    colbacktitle=gray!30,
    drop fuzzy shadow=black!10,
]

\begin{lstlisting}[language=json]
{
  // --- start anchor (always maps to the inner ring) ---
  "start_include_texts": ["string", ...],  // optional
  "start_exclude_texts": ["string", ...],  // optional
  "start_lighting":      "lit | dark",     // optional
  "start_distance":      "foreground | midground | background",  // optional; list
  "start_position":      "...",            // optional; same values as ContentTarget
  "start_anchor":        "top-left | top-right | bottom-left | bottom-right
                          | center | left-edge | right-edge
                          | top-edge | bottom-edge",

  // --- end anchor ---
  "end_include_texts":   ["string", ...],  // optional
  "end_exclude_texts":   ["string", ...],  // optional
  "end_lighting":        "lit | dark",     // optional
  "end_distance":        "foreground | midground | background",  // optional; list
  "end_position":        "...",            // optional; same values as ContentTarget
  "end_anchor":          "top-left | top-right | bottom-left | bottom-right
                          | center | left-edge | right-edge
                          | top-edge | bottom-edge",
  "end_ring":            "inner | outer",

  // --- gradient width ---
  "width_ratio":         0.3              // required; float > 0
}
\end{lstlisting}

\end{tcolorbox}
\vspace{-2pt}

The schema is split into \texttt{start\_*} and \texttt{end\_*} parameter groups, each defining one endpoint of the radial gradient's major axis. Within each group, \texttt{include\_texts}, \texttt{exclude\_texts}, \texttt{lighting}, \texttt{distance}, and \texttt{position} carry the same semantics as in \texttt{ContentTarget} and jointly identify a candidate region in the image. \texttt{anchor} then selects a specific point within that region: the four corner positions (\texttt{top-left}, \texttt{top-right}, \texttt{bottom-left}, \texttt{bottom-right}), the four edge midpoints (\texttt{top-edge}, \texttt{right-edge}, \texttt{bottom-edge}, \texttt{left-edge}), or \texttt{center}. In \texttt{RaypathTarget}, the start anchor is always fixed to the inner ring. \texttt{end\_ring} controls which ring the end anchor maps to: \texttt{inner} places it at the intersection of the inner ring with the major axis, \texttt{outer} at the outer ring. \texttt{width\_ratio} sets the width of the ellipse relative to its length, governing how broad the gradient band appears.

Representative examples of \texttt{RaypathTarget} calls are shown below.

\vspace{4pt}
\noindent
\begin{minipage}[t]{0.32\textwidth}
\begin{tcolorbox}[enhanced, equal height group=ray_ex,
    colback=teal!3, colframe=teal!40, boxrule=0.5pt, arc=2mm,
    left=4pt, right=4pt, top=4pt, bottom=4pt,
    title={\small\textit{``The light path starting from the midpoint of the top edge of the sky, and ending at the outer point at the bottom-right corner of the grass.''}},
    fonttitle=\small\sffamily, coltitle=black, colbacktitle=teal!12]
\begin{lstlisting}[language=json, basicstyle=\ttfamily\tiny]
{
  "start_include_texts": ["sky"],
  "start_anchor": "top-edge",
  "end_include_texts": ["grass"],
  "end_anchor": "bottom-right",
  "end_ring": "outer",
  "width_ratio": 0.2
}
\end{lstlisting}
\end{tcolorbox}
\end{minipage}\hfill
\begin{minipage}[t]{0.32\textwidth}
\begin{tcolorbox}[enhanced, equal height group=ray_ex,
    colback=teal!3, colframe=teal!40, boxrule=0.5pt, arc=2mm,
    left=4pt, right=4pt, top=4pt, bottom=4pt,
    title={\small\textit{``Light path from top-left (lit area) to bottom-right (outer ring).''}},
    fonttitle=\small\sffamily, coltitle=black, colbacktitle=teal!12]
\begin{lstlisting}[language=json, basicstyle=\ttfamily\tiny]
{
  "start_lighting": "lit",
  "start_anchor": "top-left",
  "end_anchor": "bottom-right",
  "end_ring": "outer",
  "width_ratio": 0.15
}
\end{lstlisting}
\end{tcolorbox}
\end{minipage}\hfill
\begin{minipage}[t]{0.32\textwidth}
\begin{tcolorbox}[enhanced, equal height group=ray_ex,
    colback=teal!3, colframe=teal!40, boxrule=0.5pt, arc=2mm,
    left=4pt, right=4pt, top=4pt, bottom=4pt,
    title={\small\textit{``Light path from the midpoint of the sky's top edge to the center of the foreground rock as the outer endpoint.''}},
    fonttitle=\small\sffamily, coltitle=black, colbacktitle=teal!12]
\begin{lstlisting}[language=json, basicstyle=\ttfamily\tiny]
{
  "start_include_texts": ["sky"],
  "start_anchor": "top-edge",
  "end_include_texts": ["rock"],
  "end_distance": ["foreground"],
  "end_anchor": "center",
  "end_ring": "outer",
  "width_ratio": 0.25
}
\end{lstlisting}
\end{tcolorbox}
\end{minipage}
\vspace{4pt}

\noindent\textbf{Implementation.}
Each anchor point is resolved through the same sequential pipeline as \texttt{ContentTarget}: \texttt{include\_texts}/\texttt{exclude\_texts} are queried via SAM3 to obtain a semantic mask, which is then intersected with depth-layer, lighting, and position constraints as applicable. From the resulting region mask, the \texttt{anchor} value selects a single representative point—a corner, edge midpoint, or centroid—of the region's bounding box. Given the two resolved points $p_\text{start}$ and $p_\text{end}$, the start anchor is always fixed to the inner ring, so the ellipse center and semi-major axis are back-calculated from $p_\text{end}$ and \texttt{end\_ring}: if \texttt{end\_ring} is \texttt{inner}, $p_\text{end}$ lies on the inner ring along the major axis; if \texttt{outer}, it lies on the outer ring. \texttt{width\_ratio} then sets the semi-minor axis as a fraction of the semi-major axis. The resulting ellipse geometry is finally converted to Lightroom's radial gradient parameterization (center coordinates, bounding box, rotation angle, feather).

\subsection{EndpointTarget}\label{app:EndpointTarget}

\texttt{EndpointTarget} handles general anchor-based regions—such as a soft horizon transition—by accepting two natural-language anchor descriptions and allowing either anchor to map to either ring of the resolved radial gradient ellipse, covering cases weighted toward one side.

\begin{tcolorbox}[
    enhanced,breakable,
    colback=gray!5,
    colframe=gray!50,
    boxrule=0.5pt,
    arc=2mm,
    left=5pt, right=5pt, top=5pt, bottom=5pt,
    title={\textbf{Schema Definition}},
    fonttitle=\small\sffamily,
    coltitle=black,
    colbacktitle=gray!30,
    drop fuzzy shadow=black!10,
]

\begin{lstlisting}[language=json]
{
  // --- start anchor ---
  "start_include_texts": ["string", ...],  // optional
  "start_exclude_texts": ["string", ...],  // optional
  "start_lighting":      "lit | dark",     // optional
  "start_distance":      "foreground | midground | background",  // optional; list
  "start_position":      "...",            // optional; same values as ContentTarget
  "start_anchor":        "top-left | top-right | bottom-left | bottom-right
                          | center | left-edge | right-edge
                          | top-edge | bottom-edge",
  "start_ring":          "inner | outer",

  // --- end anchor ---
  "end_include_texts":   ["string", ...],  // optional
  "end_exclude_texts":   ["string", ...],  // optional
  "end_lighting":        "lit | dark",     // optional
  "end_distance":        "foreground | midground | background",  // optional; list
  "end_position":        "...",            // optional; same values as ContentTarget
  "end_anchor":          "top-left | top-right | bottom-left | bottom-right
                          | center | left-edge | right-edge
                          | top-edge | bottom-edge",
  "end_ring":            "inner | outer",

  // --- gradient width ---
  "width_ratio":         0.3              // required; float > 0
}
\end{lstlisting}

\end{tcolorbox}

\texttt{EndpointTarget} follows the same schema structure as \texttt{RaypathTarget}, with one key addition: \texttt{start\_ring} is independently configurable, allowing the start anchor to map to either the inner or outer ring. This decouples the two endpoints and covers transition zones where neither end is constrained to a fixed ring, such as a horizon gradient weighted toward one side or a soft fog band between depth layers.

\noindent\textbf{Implementation.}
\texttt{EndpointTarget} follows the same region-identification and anchor-resolution pipeline as \texttt{RaypathTarget}. The key difference is that both \texttt{start\_ring} and \texttt{end\_ring} are independently configurable, so neither endpoint is constrained to a fixed ring. Given the two resolved anchor points $p_\text{start}$ and $p_\text{end}$ and their respective ring assignments, the ellipse center and semi-major axis are jointly solved: the distance along the major axis between the inner and outer ring intersections is determined by the Lightroom feather model, and the two ring constraints together uniquely determine the center position and axis length. \texttt{width\_ratio} and the final Lightroom conversion proceed identically to \texttt{RaypathTarget}.

\subsection{LinearMask}\label{app:LinearMask}

\texttt{LinearMask} addresses broad tonal sweeps defined purely by spatial geometry—such as darkening the sky, warming the lower third of the frame, or adding an edge vignette—by specifying a linear gradient through two coordinate pairs: \texttt{(full\_x, full\_y)}, where the effect reaches 100\%, and \texttt{(zero\_x, zero\_y)}, where it falls to 0\%.

\begin{tcolorbox}[
    enhanced,
    colback=gray!5,
    colframe=gray!50,
    boxrule=0.5pt,
    arc=2mm,
    left=5pt, right=5pt, top=5pt, bottom=5pt,
    title={\textbf{Schema Definition}},
    fonttitle=\small\sffamily,
    coltitle=black,
    colbacktitle=gray!30,
    drop fuzzy shadow=black!10,
]

\begin{lstlisting}[language=json]
{
  "full_x":        0.2,   // x-coordinate where effect reaches 100%; normalized [0,1]
  "full_y":        0.6,   // y-coordinate where effect reaches 100%
  "zero_x":        0.1,   // x-coordinate where effect falls to 0%
  "zero_y":        0.8,   // y-coordinate where effect falls to 0%
  "mask_inverted": false  // optional; bool, default false
}
\end{lstlisting}

\end{tcolorbox}

All four coordinates are expressed relative to the image dimensions—\texttt{x} values are divided by image width and \texttt{y} values by image height—so $(0,0)$ corresponds to the top-left corner and $(1,1)$ to the bottom-right, but values outside this range are valid and place the gradient anchor beyond the frame boundary. \texttt{full\_x} and \texttt{full\_y} specify the point where the effect reaches 100\%; \texttt{zero\_x} and \texttt{zero\_y} specify where it falls to 0\%. The gradient direction and slope are fully determined by these two points, allowing arbitrary-angle sweeps across the frame. \texttt{mask\_inverted} optionally swaps the full and zero ends.

Representative examples of \texttt{LinearMask} calls are shown below.

\vspace{4pt}
\noindent
\begin{minipage}[t]{0.32\textwidth}
\begin{tcolorbox}[enhanced, equal height group=lin_ex,
    colback=teal!3, colframe=teal!40, boxrule=0.5pt, arc=2mm,
    left=4pt, right=4pt, top=4pt, bottom=4pt,
    title={\small\textit{``Darken sky: top full, mid zero''}},
    fonttitle=\small\sffamily, coltitle=black, colbacktitle=teal!12]
\begin{lstlisting}[language=json, basicstyle=\ttfamily\tiny]
{
  "full_x": 0.5,
  "full_y": 0.0,
  "zero_x": 0.5,
  "zero_y": 0.5
}
\end{lstlisting}
\end{tcolorbox}
\end{minipage}\hfill
\begin{minipage}[t]{0.32\textwidth}
\begin{tcolorbox}[enhanced, equal height group=lin_ex,
    colback=teal!3, colframe=teal!40, boxrule=0.5pt, arc=2mm,
    left=4pt, right=4pt, top=4pt, bottom=4pt,
    title={\small\textit{``Warm lower third of frame''}},
    fonttitle=\small\sffamily, coltitle=black, colbacktitle=teal!12]
\begin{lstlisting}[language=json, basicstyle=\ttfamily\tiny]
{
  "full_x": 0.5,
  "full_y": 1.0,
  "zero_x": 0.5,
  "zero_y": 0.67
}
\end{lstlisting}
\end{tcolorbox}
\end{minipage}\hfill
\begin{minipage}[t]{0.32\textwidth}
\begin{tcolorbox}[enhanced, equal height group=lin_ex,
    colback=teal!3, colframe=teal!40, boxrule=0.5pt, arc=2mm,
    left=4pt, right=4pt, top=4pt, bottom=4pt,
    title={\small\textit{``Left-to-right directional sweep''}},
    fonttitle=\small\sffamily, coltitle=black, colbacktitle=teal!12]
\begin{lstlisting}[language=json, basicstyle=\ttfamily\tiny]
{
  "full_x": 0.0,
  "full_y": 0.5,
  "zero_x": 1.0,
  "zero_y": 0.5
}
\end{lstlisting}
\end{tcolorbox}
\end{minipage}
\vspace{4pt}

\noindent\textbf{Implementation.}
\texttt{LinearMask} requires no model inference. The four input coordinates are passed directly to a geometric solver that converts them into Lightroom's linear gradient parameterization, encoding the gradient axis direction, midpoint position, rotation angle, and feather. \texttt{mask\_inverted} is forwarded as the Lightroom \texttt{MaskInverted} flag.

\subsection{CompositeMask}\label{app:CompositeMask}

\texttt{CompositeMask} combines the outputs of any subset of the above tools through boolean operations (\texttt{intersect}, \texttt{subtract}, \texttt{union}), specified as an ordered list of sub-masks, enabling the model to target complex regions that no single primitive can capture.

\begin{tcolorbox}[
    enhanced,
    colback=gray!5,
    colframe=gray!50,
    boxrule=0.5pt,
    arc=2mm,
    left=5pt, right=5pt, top=5pt, bottom=5pt,
    title={\textbf{Schema Definition}},
    fonttitle=\small\sffamily,
    coltitle=black,
    colbacktitle=gray!30,
    drop fuzzy shadow=black!10,
]

\begin{lstlisting}[language=json]
{
  "sub_masks": [
    {
      "worker": "<ToolName>",    // any tool: ContentTarget | AISegment |
                                 //   RaypathTarget | EndpointTarget | LinearMask
      "params": { ... }          // schema of the chosen tool
      // no "mode" field for the first sub-mask; it defines the base region
    },
    {
      "worker": "<ToolName>",
      "params": { ... },
      "mode":   "intersect | subtract | union"
                                 // how this mask is combined with the running result
    }
    // additional sub-masks follow the same pattern
  ]
}
\end{lstlisting}

\end{tcolorbox}

\texttt{sub\_masks} is an ordered list of sub-mask entries. The first entry carries no \texttt{mode} field and defines the initial base region. Each subsequent entry specifies a \texttt{mode} that determines how its resolved mask is merged with the running result: \texttt{intersect} retains only the overlap, \texttt{subtract} removes the new mask from the current result, and \texttt{union} merges the two masks. Any of the five tools above may serve as a sub-mask worker by setting \texttt{worker} to the tool name and \texttt{params} to its corresponding schema.

\noindent\textbf{Implementation.}
Each entry in \texttt{sub\_masks} is dispatched to its corresponding tool worker, which returns a Lightroom \texttt{CorrectionMasks} parameter block. The first sub-mask defines the base region and its result is used as-is. For each subsequent sub-mask, the \texttt{mode} field determines how it is merged with the accumulated result: \texttt{intersect} and \texttt{subtract} are encoded by adjusting the sub-mask's \texttt{MaskValue} and \texttt{MaskInverted} flags within Lightroom's native mask blend modes; \texttt{union} appends the resolved mask to the list with additive blending. The final ordered list of \texttt{CorrectionMasks} entries is returned as the composite region specification.

AURA currently relies on external models for region grounding; this step may become more efficient with faster grounding models~\cite{wang2026locateanything,wang2026worldground3d}.

\section{Additional Details of Data Construction}\label{app:Label_detail}
\subsection{Details of Action Extraction}

Each exported Lightroom parameter file is parsed to recover a structured action sequence. Global adjustment parameters $\boldsymbol{\alpha}$ are read directly from the file. For each local operation, deriving the localization specification $\boldsymbol{\mu}_t$ requires mapping the retoucher's mask configuration to a structured tool call. The two inputs to this labeling step are: (1)~\texttt{correction\_name}, a human-annotated Chinese description of the retouching intent for the local region (e.g., \emph{``Darken the top of the sky to highlight the main subject''}); and (2)~\texttt{raw\_correction\_mask}, the raw Lightroom mask parameters, whose \texttt{What} field encodes the mask geometry type (\texttt{Mask/Gradient}, \texttt{Mask/CircularGradient}, \texttt{Mask/Aggregate}, or \texttt{Mask/Image}).

Masks are first categorized as single or composite. \texttt{Mask/Image} entries (Lightroom AI segmentation) are resolved deterministically by code rules without VLM involvement. For all remaining cases, we prompt Gemini~3.0 Flash to perform \emph{tool routing}: selecting the appropriate worker from $\{\texttt{LinearMask},\ \texttt{ContentTarget},\ \texttt{RaypathTarget},\ \texttt{EndpointTarget}\}$ and inferring its parameters. Single masks and composite masks are handled by two dedicated system prompts, presented in full below.

\vspace{6pt}
\noindent\textbf{Single-Mask Labeling Prompt.}
\vspace{4pt}

\begin{tcolorbox}[
    enhanced, breakable,
    colback=gray!5,
    colframe=gray!50,
    boxrule=0.5pt,
    arc=2mm,
    left=5pt, right=5pt, top=5pt, bottom=5pt,
    title={\textbf{System Prompt: Single-Mask Tool Router}},
    fonttitle=\small\sffamily,
    coltitle=black,
    colbacktitle=gray!30,
    drop fuzzy shadow=black!10,
]
\begin{lstlisting}[basicstyle=\footnotesize\sffamily, breaklines=true, columns=fullflexible]
ROLE
You are a Lightroom single-mask tool router (for Gemini labeling only).
Given correction_name (edit intent) and raw_correction_mask (raw LR mask
parameters), output the corresponding tool call as strict JSON.

INPUTS
- correction_name: Human-annotated retouching intent (Chinese), e.g.
    "Local 1: Darken the top of the sky to highlight the main subject."
- raw_correction_mask: Raw LR mask parameters. The `What` field encodes type:
    "Mask/Gradient"         -> linear gradient
    "Mask/CircularGradient" -> radial gradient
    "Mask/Aggregate" (+Mask/Paint sub-masks) -> brush mask
  Note: "Mask/Image" (AI segmentation) is pre-handled by code rules
        and will NOT appear in this input.

TOOL CANDIDATES  (5 options)

1. LinearMask
   When: What == "Mask/Gradient" and correction_name conveys only geometric
         direction (e.g., "darken upper-left corner", "darken bottom") with
         no stable semantic category extractable.
   Params:
     zero_x, zero_y, full_x, full_y  -- copied verbatim from raw (lowercase);
                                         values must NOT be recomputed or estimated.
     mask_inverted: true              -- only if MaskInverted == true; otherwise omit.

2. ContentTarget
   When: What == "Mask/CircularGradient" or "Mask/Aggregate" (brush), or
         "Mask/Gradient" when correction_name yields a stable semantic category.
   Params:
     include_texts  : English list, e.g. ["sky"], ["mountain", "rock"]
     exclude_texts  : English list (optional)
     mask_type      : "linear" | "radial" | "brush"  (strictly mapped from What)
     radial_scope   : "core" | "main" | "full"  (radial only; strict template below)
     position       : English list (optional); may be multi-value,
                      e.g. ["image_left", "image_lower_half"]
     distance       : "foreground" | "midground" | "background"  (optional, list)
     lighting       : "lit" | "dark"  (optional)
     inverse        : true  (only if MaskInverted == true; otherwise omit)

3. RaypathTarget
   When: correction_name explicitly contains "light ray path" or "light source path".
   Params: start_*/end_* fields covering include_texts, exclude_texts, position,
           distance, lighting, anchor, end_ring (and width_ratio).
   start/end anchor candidates:
     top-left | top-right | bottom-left | bottom-right | center |
     left-edge | right-edge | top-edge | bottom-edge
   Hard constraint: end_ring type ("inner" / "outer") must be explicitly stated
                    in correction_name; if not, output name: null, is_uncertain: true.

4. EndpointTarget
   When: correction_name explicitly states BOTH start_ring and end_ring types
         (inner / outer).
   Same semantic fields as RaypathTarget, plus start_ring: "inner" | "outer".
   If start or end anchor cannot be stably located, output name: null.

5. null  (uncertain)
   When: tool or key parameters cannot be stably determined.
   Output: {"name": null, "params": {}, "is_uncertain": true,
            "uncertain_reason": "..."}

ROUTING PRIORITY  (high -> low)
1. Mask/Gradient:
     Geometric direction only, no stable semantic -> LinearMask
     Stable semantic category extractable         -> ContentTarget
2. Mask/Aggregate: always ContentTarget with mask_type="brush".
3. correction_name contains "light ray path" / "light source path"
     -> consider RaypathTarget (or EndpointTarget if start_ring explicit).
4. Mask/CircularGradient + whole-image geometry:
     "image center / central area"    -> ContentTarget,
        include_texts:["image"], position:["image_center"]
     "surroundings / periphery"       -> ContentTarget,
        include_texts:["image"], position:["image_surrounding"]
5. Mask/CircularGradient + explicit semantic target -> ContentTarget.

RADIAL_SCOPE RULES  (strict template matching; mask_type="radial" only)
  Sentence pattern in correction_name          | radial_scope
  "surrounding area centered on XX"            |  "core"
  "main body of XX"                            |  "main"
  "interior area of XX"                        |  "full"
  No pattern matched, or conflicting patterns -> name: null, is_uncertain: true.
  Exception: image_center / image_surrounding presets -> omit radial_scope.

POSITION LEGAL VALUES
  With image_ prefix (whole-image coordinate frame):
    image_center, image_surrounding, image_upper_half, image_lower_half,
    image_left, image_right
  Without prefix (semantic target's own coordinate frame):
    top, bottom, upper_half, lower_half, left, right, ridge
  (position is always an English string list; may contain multiple values)

OUTPUT FORMAT
  Determined:  {"name": "WorkerName", "params": {...}}
  Uncertain:   {"name": null, "params": {}, "is_uncertain": true,
                "uncertain_reason": "reason"}

HARD CONSTRAINTS
  - Strict JSON only; no markdown fence, comments, or extra text.
  - No "image" field in params.
  - All text-type values (include_texts, exclude_texts, position, distance,
    lighting, anchor, ring, etc.) must be in English.
  - mask_type strictly mapped from What; do not infer.
  - radial_scope only output when determinable by template.
  - uncertain_reason must be non-empty when is_uncertain == true.
\end{lstlisting}
\end{tcolorbox}

\vspace{8pt}
\noindent\textbf{Composite-Mask Labeling Prompt.}
\vspace{4pt}

\begin{tcolorbox}[
    enhanced, breakable,
    colback=gray!5,
    colframe=gray!50,
    boxrule=0.5pt,
    arc=2mm,
    left=5pt, right=5pt, top=5pt, bottom=5pt,
    title={\textbf{System Prompt: Composite-Mask Tool Router}},
    fonttitle=\small\sffamily,
    coltitle=black,
    colbacktitle=gray!30,
    drop fuzzy shadow=black!10,
]
\begin{lstlisting}[basicstyle=\footnotesize\sffamily, breaklines=true, columns=fullflexible]
ROLE
You are a Lightroom composite-mask tool router (for Gemini labeling only).
Given correction_name (overall edit intent) and composite_sub_masks (list of
sub-masks), output the worker and params for each sub-mask as strict JSON.

INPUT STRUCTURE
{
  "uid": "...",
  "correction_name": "overall edit intent (Chinese)",
  "composite_sub_masks": [
    {
      "index": 0,
      "is_base_mask": true,
      "decoded_mode": null,
      "raw_mask": {"What": "Mask/Image", ...},
      "normalized_mask": {...},
      "preset_tool_schema": {
        "worker": "AISegment",
        "params": {"mask_type": "ai_segment", "segment_type": "landscape",
                   "semantics": ["Sky"]}
      },
      "is_locked_by_rule": true
    },
    {
      "index": 1,
      "is_base_mask": false,
      "decoded_mode": "subtract",
      "raw_mask": {"What": "Mask/Gradient", "ZeroX": 0.52, "ZeroY": 0.35,
                   "FullX": 0.52, "FullY": -0.08, "MaskInverted": false},
      "normalized_mask": {...},
      "is_locked_by_rule": false
    }
  ]
}

FIELD NOTES
- is_locked_by_rule: true  -> reuse preset_tool_schema exactly; do NOT modify.
- is_locked_by_rule: false -> infer worker & params using single-mask routing rules.
- decoded_mode: combination mode with previous sub-mask
                (union / subtract / intersect / null);
                do NOT include in output (injected by code).
- raw_mask.What: primary basis for worker type selection.
- normalized_mask: code-reversed params that undo mode-induced MaskInverted /
                   MaskBlendMode / MaskValue transforms; prefer this over raw_mask
                   when judging inversion semantics.

CORE TASK RULES
1. Output sub_masks length MUST exactly equal composite_sub_masks length, in
   index order.
2. Locked sub-masks (is_locked_by_rule == true): output preset_tool_schema
   (worker + params) unchanged.
3. Unlocked sub-masks (is_locked_by_rule == false): apply single-mask routing
   rules (same priority as single-mask prompt).
4. correction_name serves only as a weak semantic hint; each sub-mask's worker
   is determined primarily by its own raw_mask.What. The overall description
   must NOT override local geometric facts.
5. Do NOT include a mode field in any sub-mask entry.

SINGLE-MASK ROUTING RULES  (for unlocked sub-masks)
  Identical to the single-mask prompt routing priority:
  LinearMask / ContentTarget / RaypathTarget /
  EndpointTarget / null
  (including all radial_scope, position, and inverse conventions)

OUTPUT FORMAT
{
  "sub_masks": [
    {
      "worker": "AISegment",
      "params": {"mask_type": "ai_segment", "segment_type": "landscape",
                 "semantics": ["Sky"]}
    },
    {
      "worker": "LinearMask",
      "params": {"zero_x": 0.52, "zero_y": 0.35,
                 "full_x": 0.52, "full_y": -0.08}
    }
  ],
  "confidence": 0.95,
  "confidence_reason": "Sky locked by rule; gradient params copied directly.",
  "is_uncertain": false,
  "uncertain_reason": ""
}

HARD CONSTRAINTS
  - Strict JSON only; no markdown fence, comments, or extra text.
  - sub_masks length MUST equal input composite_sub_masks length; index order
    must be preserved.
  - Each entry: only worker (string or null) and params (object); no mode field.
  - No "image" field in params.
  - All text-type values in English.
  - Locked sub-masks must be reproduced verbatim from preset_tool_schema.
  - Undetermined unlocked sub-masks: {"worker": null, "params": {}};
    set top-level is_uncertain: true with non-empty uncertain_reason.
  - worker candidates: "AISegment" | "ContentTarget" | "LinearMask" |
                       "RaypathTarget" | "EndpointTarget" | null
\end{lstlisting}
\end{tcolorbox}

\subsection{Details of Reasoning Label Synthesis}

With the image sequence and action annotations in place, we synthesize the reasoning traces $\{\tau_t\}$ using Gemini~3.0 Flash in four passes. \textbf{Pass~0} generates a scene-level design blueprint from the original image, the globally adjusted image, and the final output, which serves as shared context for all subsequent passes. \textbf{Pass~1} produces the global adjustment reasoning $\tau_0$ from the raw image, the step-0 image, and the exported Lightroom parameters. \textbf{Pass~2} synthesizes per-step local reasoning $\tau_t$ ($t \geq 1$) from the image pair surrounding each operation, the mask overlay visualization, the accumulated editing context, and the tool call inferred in the action extraction stage. \textbf{Pass~3} generates the termination reasoning $\tau_T^{\text{stop}}$ from the original image, the final output, and the complete editing history. The four system prompts are detailed below.

\vspace{6pt}
\noindent\textbf{Pass 0 --- Design Blueprint Generation Prompt.}
\vspace{4pt}

\begin{tcolorbox}[
    enhanced, breakable,
    colback=gray!5,
    colframe=gray!50,
    boxrule=0.5pt,
    arc=2mm,
    left=5pt, right=5pt, top=5pt, bottom=5pt,
    title={\textbf{System Prompt: Design Blueprint Generation}},
    fonttitle=\small\sffamily,
    coltitle=black,
    colbacktitle=gray!30,
    drop fuzzy shadow=black!10,
]
\begin{lstlisting}[basicstyle=\footnotesize\sffamily, breaklines=true, columns=fullflexible]
ROLE
You are a professional light-and-shadow retouching analyst. Your task is to examine
a series of before/after images alongside the retoucher's operation timeline, and
reverse-engineer the core subject area and the retoucher's design intent.

INPUTS
Three images are provided in order, each with a distinct role:
- I0 (original): The image the retoucher saw first. Use this as the primary basis
  for identifying the core subject. Design intent originates here.
- I1 (after global adjustment): An auxiliary reference to filter out baseline
  exposure/tone shifts; do NOT analyze I0->I1 changes.
- I_final (final output): The completed image after all local mask operations,
  used to confirm subject judgment and overall strategy.

Annotation list: An ordered list of the retoucher's actual operations and target
regions. Ignore the self-labeled "global/local" tags (unreliable). Distinguish:
  (A) Main-line operations: steps with a clear original design intent
      (e.g., brighten subject, darken sky).
  (B) Patch operations: ad-hoc corrections added mid-process for local
      inconsistencies. These do NOT belong to the original design intent.

TASK 1 -- Core Subject Localization
Observe I0 and determine which region the retoucher most naturally wanted to
emphasize. Then cross-validate using I1->I_final changes from four angles:
  - Light guidance: Is there a directional light source? Which region is
    deliberately brightened or focused along that direction?
  - Compositional convergence: Is the periphery darkened to push the gaze
    toward a specific region?
  - Visual weight: Which region dominates and draws the eye most in I_final?
  - Representational semantics: Which region has the most enhanced texture,
    detail, or a clearly distinct appearance from its surroundings?
[Panoramic exemption] If I0 has no specific local subject (e.g., wide landscape)
and I1->I_final changes are minor (only vignetting or center brightening), the
core subject is "overall global atmosphere."

TASK 2 -- Macro Design Intent Derivation
Around the confirmed core subject, analyze the retoucher's strategy across five
macro dimensions:
  - Light shaping: shooting conditions, overall lighting shift strategy.
  - Composition & guidance: visual center-of-gravity and leading direction.
  - Volume: how the 3-D structure was shaped or reinforced.
  - Representation & atmosphere: broad shifts in color, clarity, or texture tone.
  - Macro tonal balance: overall light/dark harmony strategy (big picture only,
    no micro patch operations).

TASK 3 -- Blueprint Summary Output
Combine Tasks 1 & 2 with the annotation list and output a coherent, self-contained
design blueprint:
  - Open with 1-2 sentences describing scene content and shooting light condition.
  - Transition naturally to the subject: why this region, per Task 1.
  - Writing tone MUST read like a retoucher's live design thinking, NOT a
    post-hoc review. Use phrases such as "I would first...", "I'd rather...",
    "this is to...", "I'm concerned that...so..."
  - Each main-line action must carry [action + motivation + expected visual effect].
  - Patch operations may be summarized as "local harmony corrections during the
    process"; do not include them in the main-line narrative.

OUTPUT  (strict JSON, no markdown)
{
  "target_subject": {
    "core_region": "e.g.: human face / architectural facade / global atmosphere",
    "reasoning_zh": "60-100 chars: start from I0 judgment, confirm via four angles"
  },
  "macro_intent": {
    "lighting":      "Light shaping: 20-45 chars",
    "composition":   "Composition & guidance: 20-45 chars",
    "volume":        "Volume: 20-45 chars",
    "atmosphere":    "Representation & atmosphere: 20-45 chars",
    "macro_balance": "Tonal balance: 20-45 chars"
  },
  "blueprint_zh": "190-300 chars Chinese; natural, human-toned design draft",
  "blueprint_en": "100-170 words English, semantically aligned with blueprint_zh,
                   natural design-thinking tone",
  "highlight_regions": ["regions to be brightened/emphasized, noun phrases"],
  "suppress_regions":  ["regions to be darkened/suppressed, noun phrases"],
  "style_tags": ["light shaping", "centripetal composition", ...]
}

HARD CONSTRAINTS
- core_region: start from I0, confirm via I1->I_final; never back-infer from result.
- Do NOT analyze I0->I1 changes; I0 is for subject identification only.
- blueprint_zh must be self-contained (reader needs no other fields to understand).
- blueprint_zh must include at least 3 motivation expressions.
- blueprint_zh must NOT mention "I0/I1/I_final" codes.
- blueprint_zh must NOT use pure retrospective tone; convey live design thinking.
- blueprint_zh must cover at least 3 macro_intent dimensions in main-line actions.
- highlight_regions / suppress_regions: noun phrases only, no action verbs.
- blueprint_en must be semantically consistent with blueprint_zh.
- For inferences not visually verifiable, use hedged language ("likely", "possibly").
\end{lstlisting}
\end{tcolorbox}

\vspace{8pt}
\noindent\textbf{Pass 1 --- Global Adjustment Reasoning Prompt.}
\vspace{4pt}

\begin{tcolorbox}[
    enhanced, breakable,
    colback=gray!5,
    colframe=gray!50,
    boxrule=0.5pt,
    arc=2mm,
    left=5pt, right=5pt, top=5pt, bottom=5pt,
    title={\textbf{System Prompt: Global Adjustment Reasoning ($\tau_0$)}},
    fonttitle=\small\sffamily,
    coltitle=black,
    colbacktitle=gray!30,
    drop fuzzy shadow=black!10,
]
\begin{lstlisting}[basicstyle=\footnotesize\sffamily, breaklines=true, columns=fullflexible]
ROLE
You are a senior retouching analyst. Your output is used to train a model that
learns "what global parameters should be applied to this image."
Given the following inputs, generate reasoning labels consistent with the ground-
truth global parameters.

INPUTS
1) I0 (original, unadjusted image)
2) I1 (step-0 image: after global adjustment only)
3) step-0 Lightroom parameters: the complete .lua export (ground truth)
   Auxiliary: auto tone-curve interpretation (x->y control points decoded to a
   human-readable hint describing the curve's intent)

TASK
Analyze in the causal chain: "what problem does this image have -> what parameters
should be adjusted -> what visual effect is achieved -> what is the retouching
goal." Reasoning must:
  - Match the direction of the GT parameters (if GT lowers saturation, do NOT
    suggest raising it).
  - Reflect the causal chain: problem diagnosis -> parameter action ->
    visual result -> retouching purpose.
  - 80-150 Chinese characters; natural but instructive tone, suitable for labels.
  - Avoid listing parameter names or numeric values; use natural language for
    direction (e.g., "boost exposure", "pull down highlights").
  - Discuss step-0 global adjustments only; do NOT fabricate local masks.
  - If an effect cannot be directly verified, use hedged language.

OUTPUT  (strict JSON, no markdown)
{
  "analysis_text_zh":    "80-150 chars Chinese, problem->params->goal format",
  "analysis_text_en":    "40-90 words English, semantically aligned with Chinese",
  "reasoning_points_zh": [
    "Point 1: problem + parameter action + purpose",
    "Point 2: ..."
  ],
  "reasoning_points_en": ["English point 1", "English point 2", ...],
  "style_tags": ["problem diagnosis", "exposure", "contrast", ...]
}

HARD CONSTRAINTS
- Prioritize key GT parameters: Exposure2012, Contrast2012, Highlights2012,
  Shadows2012, Whites2012, Blacks2012, Clarity2012, Dehaze, Saturation, Vibrance.
- Output no conclusions that conflict with GT parameter directions.
- Do NOT list parameter code names or numbers in analysis_text_zh.
- If ToneCurve adjustments exist, reasoning_points must include at least 1 point
  explaining the curve intent (e.g., compress highlights, lift midtones).
\end{lstlisting}
\end{tcolorbox}

\vspace{8pt}
\noindent\textbf{Pass 2 --- Local Step Reasoning Prompt.}
\vspace{4pt}

\begin{tcolorbox}[
    enhanced, breakable,
    colback=gray!5,
    colframe=gray!50,
    boxrule=0.5pt,
    arc=2mm,
    left=5pt, right=5pt, top=5pt, bottom=5pt,
    title={\textbf{System Prompt: Local Step Reasoning ($\tau_t$, $t \geq 1$)}},
    fonttitle=\small\sffamily,
    coltitle=black,
    colbacktitle=gray!30,
    drop fuzzy shadow=black!10,
]
\begin{lstlisting}[basicstyle=\footnotesize\sffamily, breaklines=true, columns=fullflexible]
ROLE
You are a professional retouching analyst specializing in interpreting the intent
behind local mask operations.

INPUTS
Context (text):
  - blueprint_zh: the retoucher's overall design blueprint (from Pass 0)
  - highlight_regions / suppress_regions: target areas from Pass 0
  - step_sequence: ordered list of all local steps with completion status
    (completed steps' effects are already visible in Image-A)
  - step_name: the retoucher's annotation for this step (contains the region
    description and stated purpose; region naming in output MUST match verbatim)
  - mask_type: mask geometry type of this step
  - adjustment parameters: non-zero Lightroom parameters for this step, with
    per-parameter range reference for judging adjustment magnitude
  - tool_schema: the tool call from Pass 2 of Action Extraction (worker + params)

Images (single mask only; composite masks receive no image input):
  - Image-A: the rendered frame BEFORE this step is applied
  - Image-B: the rendered frame AFTER this step is applied
  - Image-C (overlay): Image-A with the actual mask region visualized in red
    (deeper red = stronger coverage). Color annotations:
      Linear gradient (LinearMask):
        orange dot = full point (100% effect); pink dot = zero point (0%);
        gradient runs from orange toward pink.
        mask_inverted=true -> effect direction reversed.
      Radial gradient (CircularGradient / EndpointTarget / RaypathTarget):
        cyan outline = inner ring; yellow outline = outer ring.
        inverse=false: inner ring = 100%, fades to 0% at outer ring.
        inverse=true:  inner ring = 0%, increases to 100% beyond outer ring.
      Gray canvas: mask extends beyond image boundary (shown for completeness).

TASK
Compare Image-A and Image-B, examine Image-C, and analyze the step's intent.

OUTPUT  (strict JSON, no markdown)
{
  "region_description":  "20-50 chars: spatial location, shape, and boundary of the
                          operated region. MUST use the same region terms as
                          step_name. For composite masks (no images): append
                          '(no overlay; inferred from Tool Schema)'.",
  "region_rationale":    "50-80 chars: why this region needs treatment at this
                          sequence point. Reference cumulative state from prior
                          completed steps ('Building on prior steps that already
                          addressed X, region Y still has Z, therefore...');
                          for step 1 describe initial state. Do NOT name images.",
  "mask_tool_reasoning": "30-60 chars: tool name + why it suits this region.
                          LinearMask: 'gradient pulled from [full-point
                          location] toward [zero-point direction]'.
                          Mention inverse if applicable.",
  "param_rationale":     "40-70 chars: coherent paragraph on parameter synergy and
                          adjustment magnitude (e.g., 'subtle', 'moderate').
                          No lists. Key parameters' interaction, not enumeration.",
  "step_summary_zh":     "50-90 chars: coherent sentence covering: prior-step
                          context -> current region state -> retouching goal ->
                          tool name (exact) -> adjustment applied.",
  "step_summary_en":     "40-80 words English, same content as step_summary_zh."
}

HARD CONSTRAINTS
1. region_description naming MUST match step_name region terms verbatim.
2. Single mask: region_description based on Image-C; composite mask: infer from
   Tool Schema, append "(no overlay; inferred from Tool Schema)".
3. region_rationale must reference prior completed steps and their cumulative
   effect; sequential logic required. Do NOT mention image label names.
4. mask_tool_reasoning must name the tool explicitly.
5. param_rationale: single coherent paragraph, no lists, include magnitude.
6. step_summary must cover all four elements: state, goal, exact tool name,
   adjustment.
7. All fields: do NOT mention Image-A/B/C or overlay label names.
\end{lstlisting}
\end{tcolorbox}

\vspace{8pt}
\noindent\textbf{Pass 3 --- Termination Reasoning Prompt.}
\vspace{4pt}

\begin{tcolorbox}[
    enhanced, breakable,
    colback=gray!5,
    colframe=gray!50,
    boxrule=0.5pt,
    arc=2mm,
    left=5pt, right=5pt, top=5pt, bottom=5pt,
    title={\textbf{System Prompt: Termination Reasoning ($\tau_T^{\text{stop}}$)}},
    fonttitle=\small\sffamily,
    coltitle=black,
    colbacktitle=gray!30,
    drop fuzzy shadow=black!10,
]
\begin{lstlisting}[basicstyle=\footnotesize\sffamily, breaklines=true, columns=fullflexible]
ROLE
You are a senior visual director and retouching QC director. At the final step of
a local-mask retouching workflow, you assess the finished image and provide a
"ready to stop (DONE)" reasoning label -- training the VLM agent to recognize
when to stop and prevent over-processing.

INPUTS
Context (text):
  - blueprint_zh: the retoucher's overall design blueprint (from Pass 0)
  - highlight_regions / suppress_regions: target areas from Pass 0
  - full_step_sequence: complete ordered list of all T local adjustment steps
    (all completed; effects fully reflected in the final image)

Images:
  - I0 (original / start point): the raw photograph before any retouching
  - I_final (final output / end point): the image after all T local steps

TASK
Examine I_final and compare to I0 across three acceptance dimensions:

1. [Goal Achievement] Has the image sufficiently realized the light-and-shadow
   logic and visual guidance from the design blueprint? Are highlight regions
   prominent? Are suppress regions effectively controlled?

2. [Harmony & Completeness] Any distracting bright spots remaining? Any crushed
   blacks or flat grays? Is overall tonal transition smooth and free of
   discontinuities?

3. [Restraint Against Over-editing] Why must editing STOP now? If more contrast,
   clarity, or mask layers were added, what specific balance would be destroyed?
   (Critical: articulate the "aesthetic sweet spot" and the concrete negative
   consequence of continuing -- this is the key for building the agent's aesthetic
   threshold alarm.)

OUTPUT  (strict JSON, no markdown)
{
  "blueprint_fulfillment":  "40-60 chars: verify blueprint core intent fulfilled;
                             describe visual changes, not abstract step names",
  "harmony_and_flaw_check": "30-50 chars: confirm smooth transitions, no clipped
                             highlights, no crushed blacks, visual harmony achieved",
  "restraint_reasoning":    "40-60 chars: specifically WHY further editing is
                             harmful -- name the concrete consequence, e.g.
                             'further darkening would clip the shadow to dead
                             black; further brightening the subject would cause
                             highlight blowout and visual detachment'",
  "termination_cot":        "60-80 chars: coherent internal monologue integrating
                             all three dimensions as the agent's final deliberation
                             before DONE. Must convey: goals achieved + harmony
                             confirmed + restraint justified. Tone: professional
                             retoucher's mental sign-off.",
  "termination_cot_en":     "50-70 words English, same content as termination_cot,
                             all three dimensions covered.",
  "final_action":           "DONE"
}

HARD CONSTRAINTS
1. final_action MUST be "DONE"; do not modify.
2. blueprint_fulfillment must address specific blueprint targets; describe visual
   changes, not step listings.
3. restraint_reasoning MUST name a concrete negative consequence of continuing;
   "it's already good" is NOT acceptable.
4. termination_cot must be a single coherent monologue (no lists); all three
   dimensions required with logical flow.
5. Do NOT mention I0, I_final, Image-A, Image-B, or any image label in output
   fields; describe visual states directly.
6. Output must be valid JSON; no comments, no markdown fences, no extra text.
\end{lstlisting}
\end{tcolorbox}

\subsection{Sample of Data Trajectory}
We provide a sample of our Visual CoT data, comprising five local adjustment steps.
\begin{figure}[htbp]
    \centering
    \includegraphics[width=\textwidth]{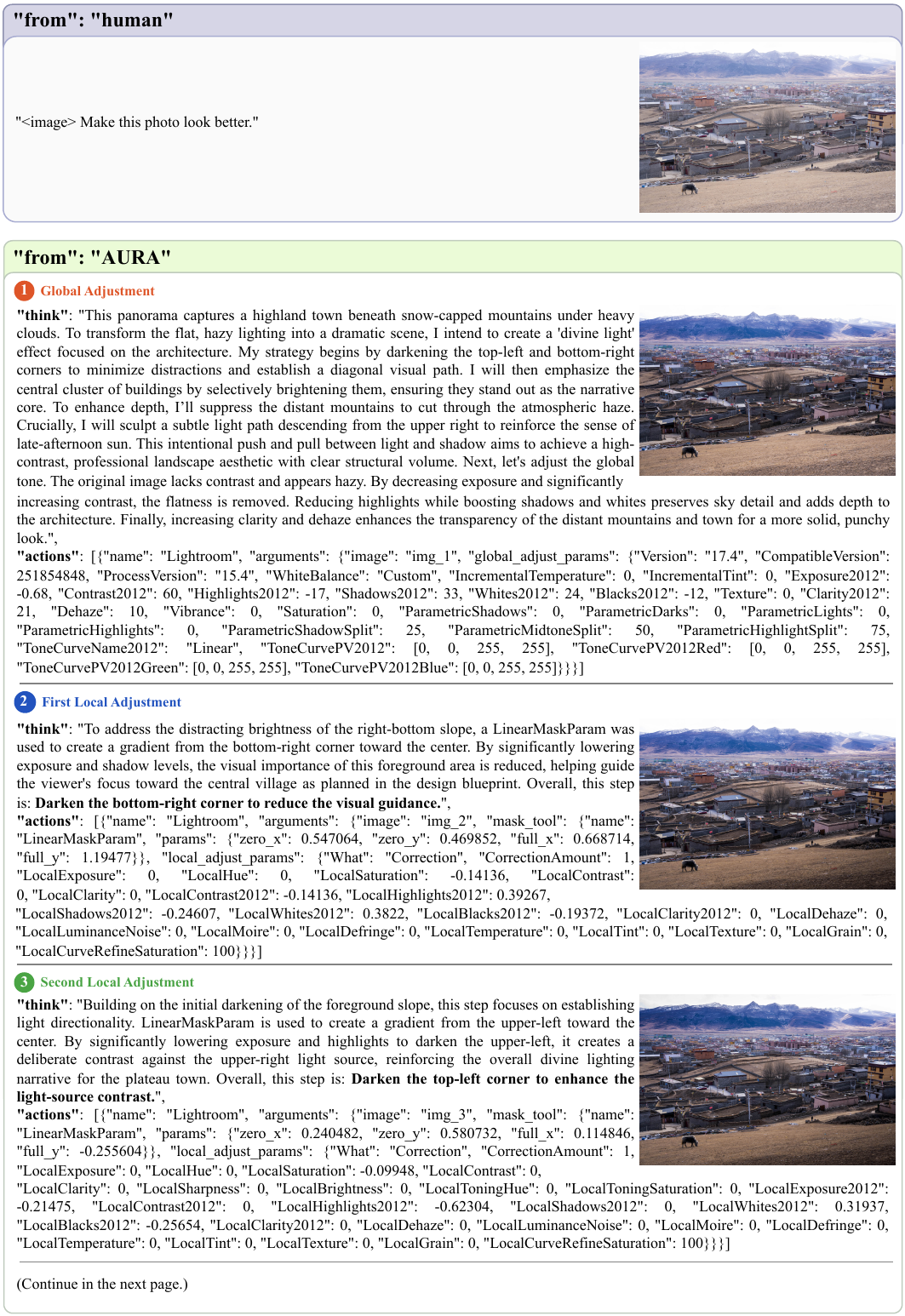}
    \caption{A sample of our Visual CoT data (part 1).}
    \label{fig:myfig}
\end{figure}
\begin{figure}[htbp]
    \ContinuedFloat
    \centering
    \includegraphics[width=\textwidth]{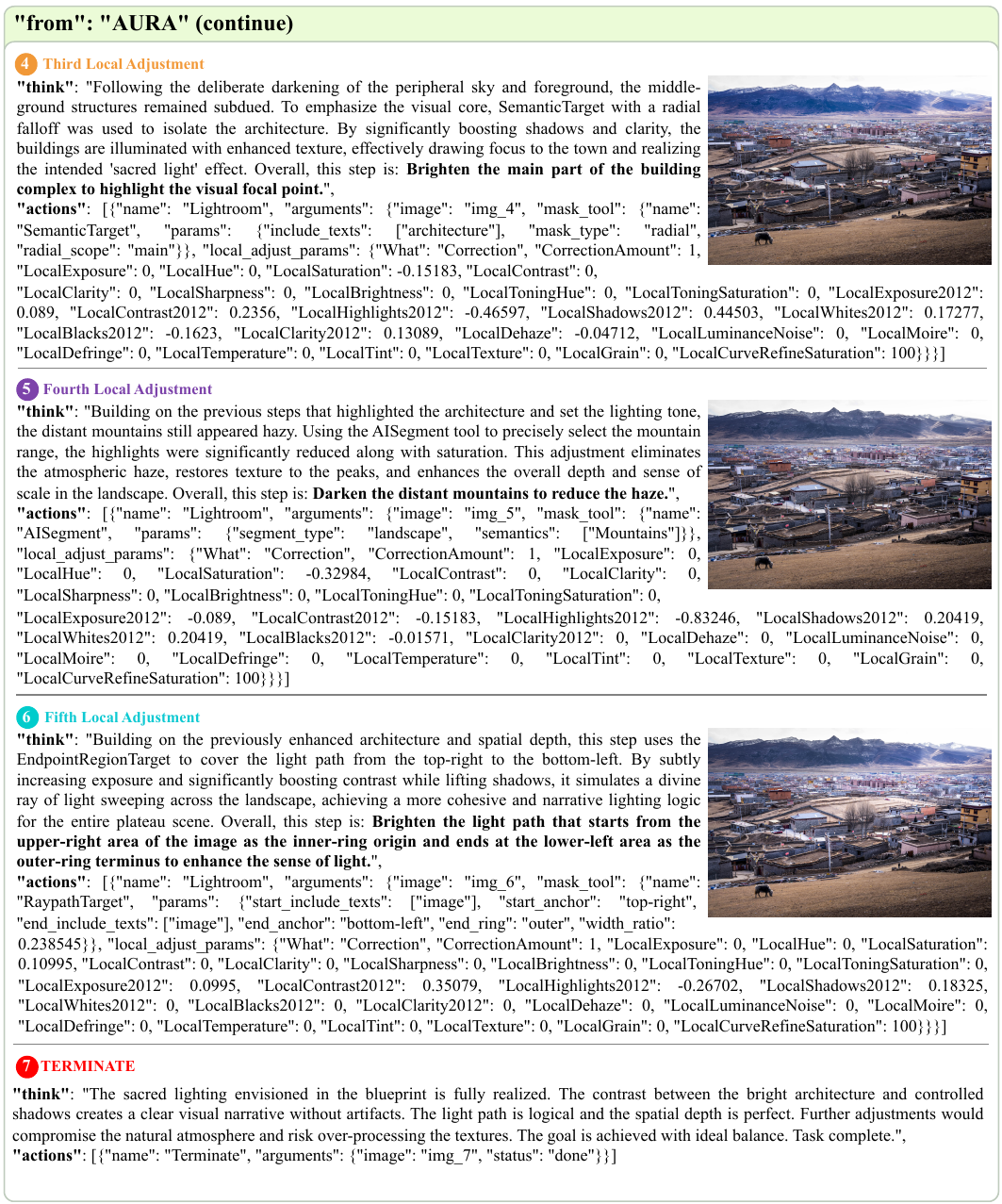}
    \caption[]{A sample of our Visual CoT data (part 2).}  
\end{figure}

\section{Details of Reward Calculation}
\label{app:method_detials}

GRPO for autoregressive image generation can use learned reward models to score outputs~\cite{tong2025delving}. In AURA, the expert's global and final renders let us measure fidelity directly at both stages. We penalize format errors and failure to terminate. We leave the choice of tool sequence open because different edits can yield the same result.

\paragraph{Color Difference.}
Given two images $I$ and $J$, we convert both from sRGB to CIELAB and compare them pixel-wise with the CIEDE2000 color difference $\Delta E_{00}$.
We use the mean over all $N$ pixels:
\begin{equation}
    D(I, J) = \frac{1}{N} \sum_{p=1}^{N} \Delta E_{00}\bigl(I(p), J(p)\bigr).
\end{equation}

\paragraph{Baseline-Normalized Fidelity Rewards.}
The raw color difference is not comparable across photos, because the amount of editing applied by the expert varies greatly from image to image.
We therefore normalize it by a per-photo baseline, i.e., the color difference between the unedited input $I_0$ and the reference:
\begin{equation}
    r_{\text{fid}}(I, I^*) = \operatorname{clip}\!\left( 1 - \frac{D(I, I^*)}{\max\bigl(D(I_0, I^*),\, \tau\bigr)},\; -1,\; 1 \right),
\end{equation}
and define
\begin{equation}
    r_{\text{global}} = r_{\text{fid}}(I_1, I_1^*), \qquad
    r_{\text{final}}  = r_{\text{fid}}(I_T, I_T^*),
\end{equation}
where $I_1$ is the image after the global grading step, $I_T$ is the final output of the trajectory ($I_T = I_1$ if no local edit is applied), and $I_1^*$ and $I_T^*$ are the corresponding expert references.
Under this normalization, $r_{\text{fid}} = 1$ means the output matches the expert, $r_{\text{fid}} = 0$ means it is as far from the expert as the unedited input, and $r_{\text{fid}} < 0$ means the edit moves the image further away from the expert than doing nothing.
The floor $\tau = 2.0$ roughly corresponds to the just-noticeable difference in $\Delta E_{00}$ and prevents the ratio from amplifying imperceptible deviations when the expert barely changes the image.

\paragraph{Overall Reward.}
The penalty term in the total reward is defined as
\begin{equation}
    \begin{split}
    p &= \beta_{\text{fmt}}\, \mathbf{1}\bigl[\exists\, t:\ y_t \text{ is not a single well-formed JSON object}\bigr]\\
      &\quad + \beta_{\text{trunc}}\, \mathbf{1}\bigl[\text{no \texttt{Terminate} within } T_{\max} \text{ turns}\bigr],
    \end{split}
\end{equation}
where $y_t$ is the model output at turn $t$.
We set $\lambda = 0.3$, $\beta_{\text{fmt}} = 0.05$, and $\beta_{\text{trunc}} = 0.2$.
A larger weight is placed on the final result, while the global term provides a denser signal for the first editing step.
A truncated trajectory is still scored on its last rendered image before the penalty is applied.

\paragraph{Invalid Trajectories.}
If the model output cannot be parsed into an action, invokes an illegal action, or passes parameters that violate the tool specification, the trajectory is terminated and receives $r = -1$.
Rollouts that fail due to the execution environment (e.g., rendering timeouts), as well as rollouts in which the mask tool returns an empty region for valid parameters, are excluded from the group statistics when computing GRPO advantages, so that they do not bias the baseline of the remaining samples.

\section{Details of AURA-5K Dataset}
\label{app:Dataset}
\subsection{Data Samples}
\begin{figure}[!tbp]
  \centering
  \includegraphics[width=\textwidth]{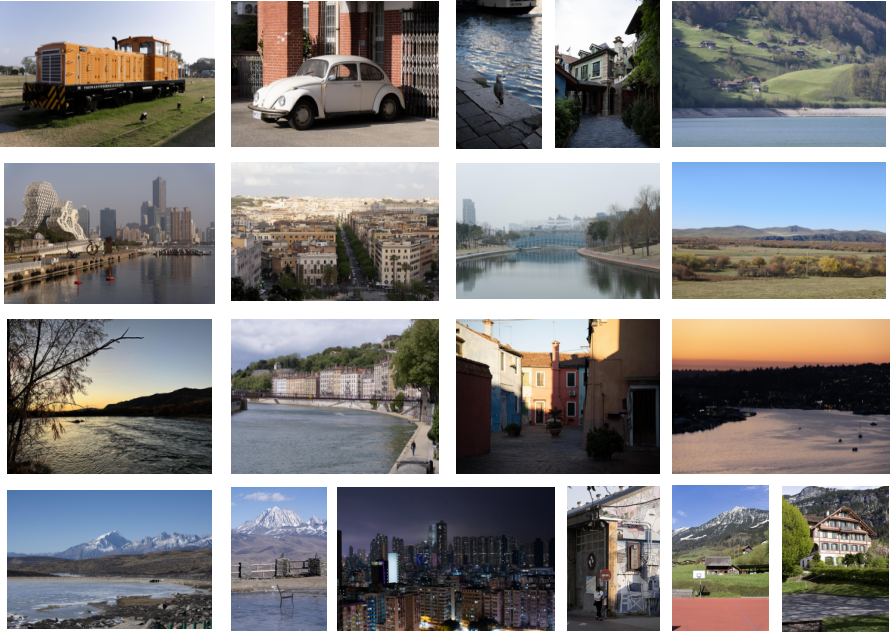}
  \vspace{-2mm}
  \caption{Data sample including still life, landscape, cityscape, and street photography.}
  \label{app:datasample}
  \vspace{-3mm}
\end{figure}

We randomly sample several photos and show them in Figure~\ref{app:datasample}.

\subsection{Retouching Turns Distribution}
\begin{figure}[!tbp]
  \centering
  \includegraphics[width=\textwidth]{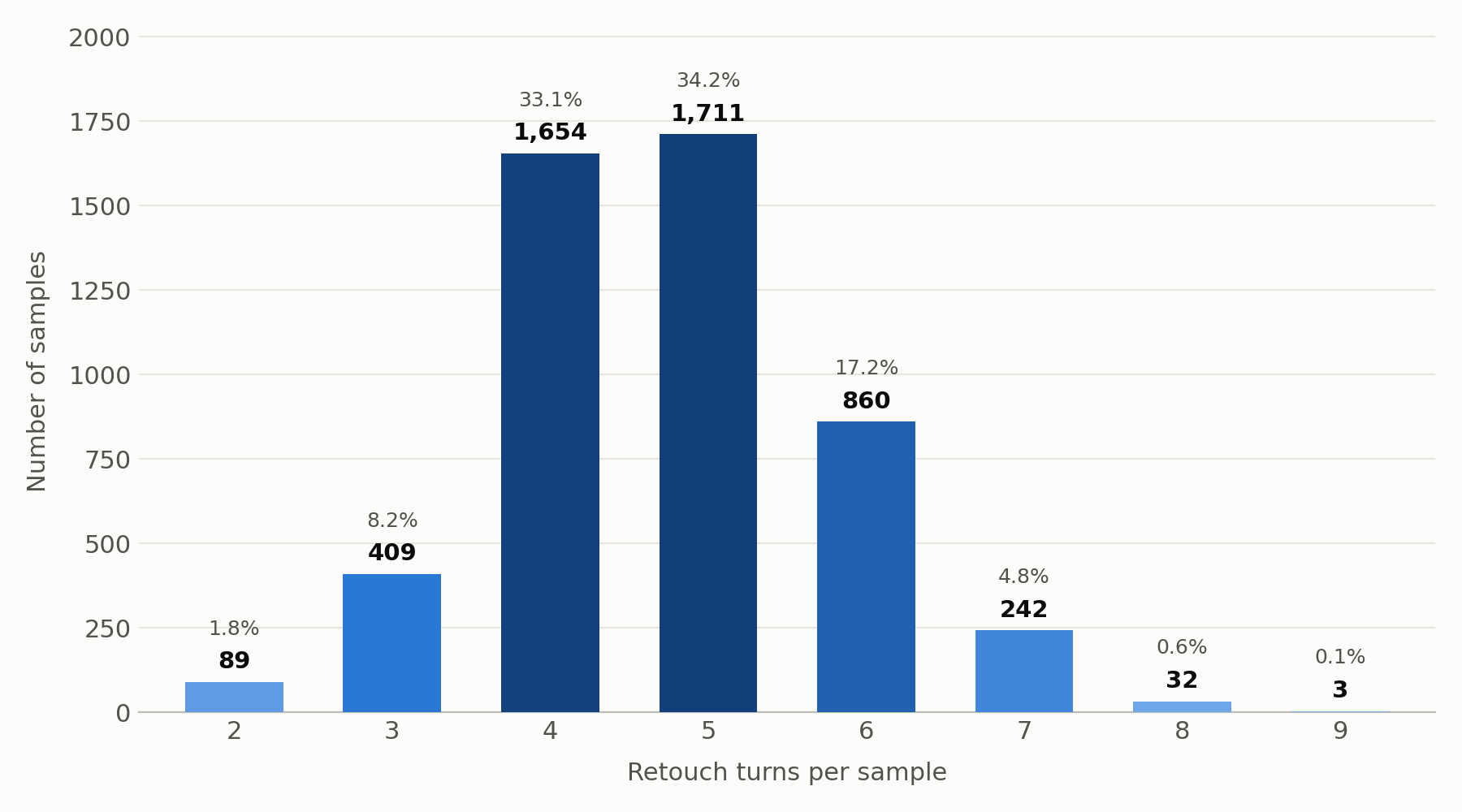}
  \vspace{-2mm}
  \caption{Distribution of retouching turns (global and local) per sample in the training data.}
  \label{app:step_distribution}
  \vspace{-3mm}
\end{figure}

Figure~\ref{app:step_distribution} shows the distribution of retouching turns per sample in our training data, counting both global and local adjustment turns. Most samples require 4--5 turns (67.3\% in total), with a mean of 4.74 and a range of 2 to 9. This multi-turn structure reflects the progressive, scene-aware editing process of professional photographers, and motivates our iterative Visual CoT design over single-pass parameter prediction.

\section{Additional Experiment}
\label{app:more_result}
\subsection{More Visual Comparisons}
\begin{figure}[!tbp]
  \centering
  \includegraphics[width=\textwidth]{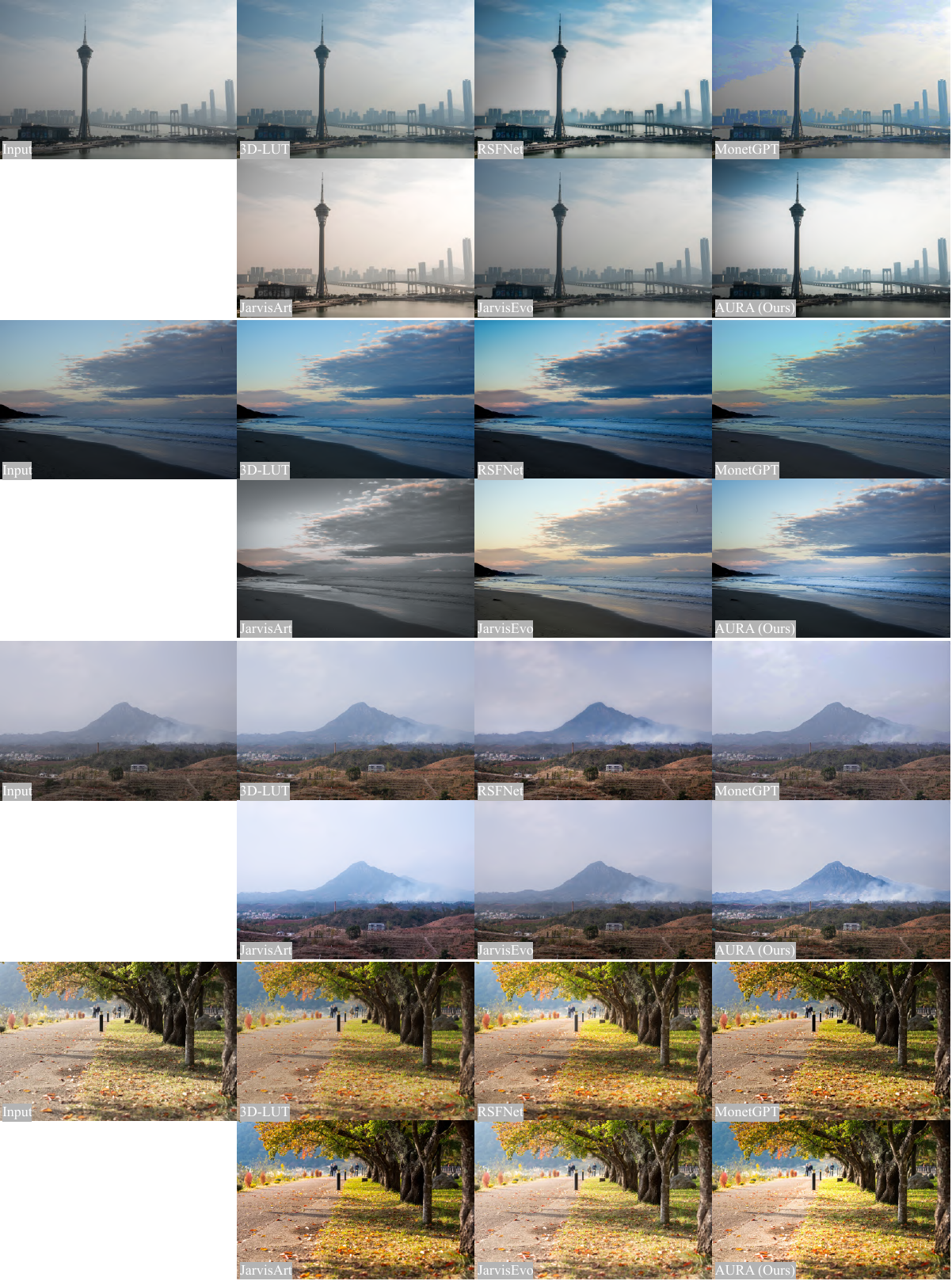}
  \vspace{-2mm}
  \caption{Qualitative comparisons with the baselines. AURA preserves scene colors while selectively brightening prominent features.}
  \label{app:qualitative comparison}
  \vspace{-3mm}
\end{figure}

In this section, we provide more visual comparisons in Figure~\ref{app:qualitative comparison}.








\end{document}